\documentclass{article}

\PassOptionsToPackage{numbers, compress}{natbib}

\usepackage[main, final]{neurips_2026}

\newif\ifreview
\reviewfalse 

\PassOptionsToPackage{table,dvipsnames}{xcolor}
\usepackage[utf8]{inputenc}%
\usepackage[T1]{fontenc}%
\usepackage{hyperref}%
\usepackage{url}%
\usepackage{booktabs}%
\usepackage{amsfonts}%
\usepackage{nicefrac}%
\usepackage{silence}
\usepackage{microtype}%
\usepackage{xcolor}%

\usepackage{wrapfig}

\usepackage{graphicx}
\usepackage{subcaption}
\usepackage{booktabs}%

\usepackage{hyperref}
\definecolor{mydarkblue}{rgb}{0,0.08,0.45}
\hypersetup{
  pdfborder=0 0 0,
  colorlinks=true,
  linkcolor=mydarkblue,
  citecolor=mydarkblue,
  filecolor=mydarkblue,
  urlcolor=mydarkblue
}

\usepackage{amsmath}
\usepackage{amssymb}
\usepackage{mathtools}
\usepackage{amsthm}

\usepackage[capitalize,noabbrev]{cleveref}

\usepackage{url}

\usepackage{multirow}
\usepackage{adjustbox}
\usepackage{pdflscape}
\usepackage{caption}
\usepackage{pifont}
\usepackage{booktabs}
\usepackage{colortbl}
\usepackage[table,dvipsnames]{xcolor}
\usepackage{tabularx}

\usepackage{booktabs}
\usepackage{multirow}
\usepackage{soul}
    \usepackage{makecell}
\usepackage{amsmath}
\usepackage{blindtext}
\usepackage{enumitem}

\usepackage{algorithm}
\usepackage{algorithmic}

\usepackage{graphicx}

\usepackage{booktabs, array}

\usepackage{color}%
\definecolor{skyblue}{rgb}{0.85, 0.95, 1.0}
\definecolor{mygray}{gray}{0.9}%
\definecolor{myblue}{rgb}{0.8,0.9,1}%

\definecolor{ObsColor}{HTML}{5B9A45}%
\definecolor{PredColor}{HTML}{C0504D}%

\newcommand{\xmark}{\textcolor{black}{\ding{55}}}
\newcommand{\ckmark}{\textcolor{black}{\ding{52}}}

\newcolumntype{C}{>{\centering\arraybackslash}X}
\def\PM#1{\scriptsize{\textpm#1}}

\usepackage[normalem]{ulem}%

\definecolor{revcolor}{RGB}{0,0,255}%
\definecolor{delcolor}{RGB}{200,0,0}%
\newcommand{\rev}[1]{\ifreview{\color{revcolor}#1}\else#1\fi}
\newcommand{\del}[1]{\ifreview{\color{delcolor}\sout{#1}}\else\ignorespaces\fi}

\usepackage{amsmath,amssymb}
\usepackage{booktabs}
\usepackage{tabularx}
\usepackage{array}
\usepackage{makecell}

\newcolumntype{Y}{>{\raggedright\arraybackslash}X}

\usepackage{amsthm}

\usepackage{bbm}

\usepackage{amsthm}
\usepackage{amsmath, amssymb}

\theoremstyle{plain}
     
\newtheorem{proposition}{Proposition}[section]

\usepackage{amsmath,amsfonts,bm}

\def\eqref#1{equation~\ref{#1}}

\def\1{\bm{1}}

\def\rva{{\mathbf{a}}}

\def\rvc{{\mathbf{c}}}

\def\rvh{{\mathbf{h}}}
\def\rvu{{\mathbf{i}}}

\def\rvm{{\mathbf{m}}}

\def\rvq{{\mathbf{q}}}

\def\rvs{{\mathbf{s}}}

\def\rvu{{\mathbf{u}}}

\def\rvx{{\mathbf{x}}}

\def\rvz{{\mathbf{z}}}

\def\rmE{{\mathbf{E}}}

\def\rmM{{\mathbf{M}}}

\def\rmU{{\mathbf{U}}}
\def\rmV{{\mathbf{V}}}

\def\rmX{{\mathbf{X}}}

\def\rmZ{{\mathbf{Z}}}

\DeclareMathAlphabet{\mathsfit}{\encodingdefault}{\sfdefault}{m}{sl}
\SetMathAlphabet{\mathsfit}{bold}{\encodingdefault}{\sfdefault}{bx}{n}

\def\gB{{\mathcal{B}}}

\usepackage{scalerel}
\newcommand{\sth}[1]{^{\scaleto{(#1)}{5.5pt}}}
\newcommand{\mth}{\sth{m}}
\newcommand{\tth}[1]{${#1}^{\text{th}}$}
\newcommand{\obs}{\mathcal{O}}
\newcommand{\oth}{\sth{\obs}}
\newcommand{\miss}{\mathcal{M}}

\def\[#1\]{\begin{equation}\begin{aligned}#1\end{aligned}\end{equation}}

\newcommand{\ours}{CEPA}

\newcommand{\res}[2]{#1{\scriptsize $\pm$#2}}

\usepackage{accents}
\newlength{\dhatheight}
\newcommand{\doublehat}[1]{%
    \settoheight{\dhatheight}{\ensuremath{\hat{#1}}}%
    \addtolength{\dhatheight}{-0.35ex}%
    \widehat{\vphantom{\rule{1pt}{\dhatheight}}%
    \smash{\widehat{#1}}}}

\title{Context-Aware Generative Imputation for Robust Multimodal Learning in Missing Modality Scenarios}

\author{%
  Jungwon Choi \quad Juho Lee \\
  Kim Jaechul Graduate School of AI, KAIST \\
  \texttt{\{jungwon.choi, juholee\}@kaist.ac.kr} \\
}

\begin{document}

\maketitle

\begin{abstract}
  Multimodal models \del{deployed in real-world settings }often suffer from missing data modalities due to acquisition costs, privacy constraints, or sensor failures, leading to severe performance degradation. Existing approaches based on shared representations or expert routing struggle when modality-specific information is absent. \del{A key challenge is that, when}\rev{When} a modality is unobserved, the target representation is not uniquely identifiable, making naive latent prediction prone to degenerate or collapsed solutions. We propose Cross-modal Embedding Prediction and Alignment (\ours), a framework that addresses missing modalities through task-driven latent representation imputation rather than raw input synthesis. \ours\ employs masked representation learning with data-driven masking patterns and a context-conditional distribution alignment objective that stabilizes latent prediction and \del{prevents}\rev{mitigates} representation collapse. We evaluate \ours\ on the MIMIC multimodal benchmark spanning EHR time-series, chest X-rays, and \del{clinical notes}\rev{radiology reports}, across three clinical prediction tasks \del{under both controlled (MCAR) and naturally occurring (MNAR) modality absence} \rev{under controlled missing-modality patterns, and on the CMU-MOSEI sentiment benchmark}. \ours\ \del{consistently outperforms}\rev{achieves comparable or better performance than} prior missing-modality methods, with ablations confirming the contribution of adaptive masking and context-conditional alignment. \rev{Code is available at \url{https://github.com/jungwon-choi/CEPA}.}

\end{abstract}

\section{Introduction}

\looseness=-1 Multimodal learning integrates complementary information from heterogeneous sources such as images, text, and time-series signals~\citep{wu2024deep,zong2024self}, but most frameworks assume all modalities are present at both training and inference. In practice, this assumption rarely holds. Modalities are absent due to acquisition costs, privacy restrictions, sensor failures, or data linkage~\citep{hayat2022medfuse,zhang2022m3care,yao2024drfuse}, and incomplete inputs often cause severe performance degradation~\citep{ma2021smil,li2025simmlm}. In real deployment, these absences are typically informative rather than uniformly random. A chest X-ray may be skipped when a patient is clinically stable, and a sensor stream may be dropped when its readings appear redundant. \del{Such missing-not-at-random (MNAR) patterns mean that evaluation should reflect natural modality availability rather than synthetic uniform masking.} \rev{These patterns motivate evaluating \del{not only controlled missing-modality protocols but also the modality availability naturally observed in the data}\rev{both controlled missing-modality protocols and the naturally observed modality availability}.}

\looseness=-1 Existing approaches to missing-modality scenarios fall into three paradigms. \textit{Generative imputation}~\citep{boyko2025imputmae} reconstructs missing raw data through autoencoders, but is expensive for high-dimensional modalities and exhibits semantic drift that degrades downstream tasks. \textit{Feature alignment}~\citep{wang2023multi,zhang2022m3care} projects modalities into a shared space, but fails when modalities carry disjoint information or different temporal resolutions. \textit{Domain-specific architectures}~\citep{hayat2022medfuse,zhang2022m3care,yao2024drfuse} embed task-specific inductive biases that limit applicability to new domains. Other strategies, including meta-learning~\citep{ma2021smil}, disentanglement~\citep{wang2023multi,yao2024drfuse,robinet2024drim}, and contrastive learning~\citep{wu2024multimodal}, extend these paradigms but inherit limitations.

Across these paradigms, missing-modality learning is cast as a reconstruction or corruption problem. When a modality is unobserved, however, there is no uniquely identifiable ground-truth representation, so pointwise reconstruction objectives are ill-posed and often induce representation collapse. Distribution-level supervision is therefore a more natural target than pointwise reconstruction.

In this work, we introduce \ours, \textbf{C}ross-modal \textbf{E}mbedding \textbf{P}rediction and \textbf{A}lignment, a framework that imputes missing-modality embeddings in latent space rather than reconstructing raw inputs. Inspired by masked representation learning~\citep{he2022masked,assran2023self}, \ours\ predicts missing-modality embeddings from observed ones. We propose an \emph{adaptive cross-modal masking strategy} that learns conditional masking patterns, and a \emph{context-conditional distribution alignment} objective that aligns predicted embeddings with the distribution of observed ones for contextually similar samples, acting as a task-coupled regularizer that mitigates representation collapse.
\vspace{-0.3em}

Our main contributions are as follows\rev{ (related work is in Appendix~\ref{app:related_work})}:
\begin{itemize}[leftmargin=5mm,topsep=0pt,itemsep=1pt]
    \item We propose \ours, which learns adaptive cross-modal masking patterns and uses them to train a cross-modal embedding predictor that imputes missing modalities at the latent level, avoiding the cost and semantic drift of raw-input reconstruction.
    \item We introduce a context-conditional characteristic-function alignment loss that regularizes predicted embeddings against context-similar observations, \del{preventing}\rev{mitigating} the representation collapse common to ground-truth-free imputation.
    \item On three MIMIC clinical tasks \rev{and the CMU-MOSEI sentiment benchmark}, \ours\ \del{outperforms}\rev{achieves comparable or better performance than} recent missing-modality baselines under controlled evaluation\del{ and continues to lead when modality absence follows the natural missing}.
\end{itemize}
\vspace{-0.5em}

\section{Methods}

\rev{To handle missing modalities, \ours\ predicts their representations from the observed ones instead of reconstructing raw inputs (Figure~\ref{fig:overview}). \ours\ combines three components: an \emph{adaptive masking} module, a \emph{representation predictor} $g_\phi$, and a \emph{context-conditional characteristic-function (CF) alignment} term. First, the masking module hides a subset of the informative observed tokens, which discourages trivial solutions and pushes the predictor to exploit cross-modal correlations. Second, the predictor fills in representations for both these hidden tokens and the fully missing modalities through cross-modal interactions. Third, the CF term keeps these imputations distributionally consistent with the observed embeddings of contextually similar samples, regularizing the predictor against collapse.}

\vspace{-0.5em}
\subsection{Problem Setup and Notations}
Consider a multimodal dataset consisting of $N$ data points, where each point may have only a subset of the $M$ modalities observed. Let $[M] := \{1,\dots,M\}$ denote the set of all modalities and $[N] := \{1,\dots,N\}$ the set of data indices. For each $i \in [N]$, we denote by $\obs_i \subseteq [M]$ the set of modalities observed for the \tth{i} data point, and the set of missing modalities as $\miss_i := [M] \setminus \obs_i$. The dataset is then given by $\mathcal{D} = \{ (\rmX_i\sth{\obs_i}, y_i)\}_{i=1}^N$ where $\rmX_i\sth{\obs_i} := \{ \rmX_i\mth \}_{m \in \obs_i}$ collects the observed modality-specific inputs for the \tth{i} point,  $\rmX_i\mth$ denotes the observation from the \tth{m} modality corresponding to the \tth{i} input, and $y_i$ denotes the label corresponding to $\rmX_i$. For notational simplicity, we omit the sample index $i$ when the context is clear.

We consider a collection of modality-specific encoders $\{ \mathcal{E}\mth \}_{m \in [M]}$, where $\mathcal{E}\mth$ denotes the encoder associated with the \tth{m} modality. We assume that each modality-specific tokenized input $\rmX\mth$ admits a natural sequential structure, represented as
$\rmX\mth := [\rvx\mth_1, \dots, \rvx\mth_{L\mth}]$ where $\rvx\mth_t$ denotes the \tth{t} token and $L\mth$ is the sequence length. Such sequential structures arise naturally across diverse data modalities, including image patches in vision models, (subword) tokens in text, and temporal segments in time-series data. Each modality is processed by its corresponding encoder $\mathcal{E}\mth$, yielding a representation
$\rmZ\mth = [\rvz\mth_1,\dots, \rvz\mth_{L\mth}] \in \mathbb{R}^{L\mth \times d_m}$ where $d_m$ denotes the dimensionality of the token-level features for modality $m$.

\begin{figure*}[t]
        \centering
        
        \includegraphics[width=\linewidth]{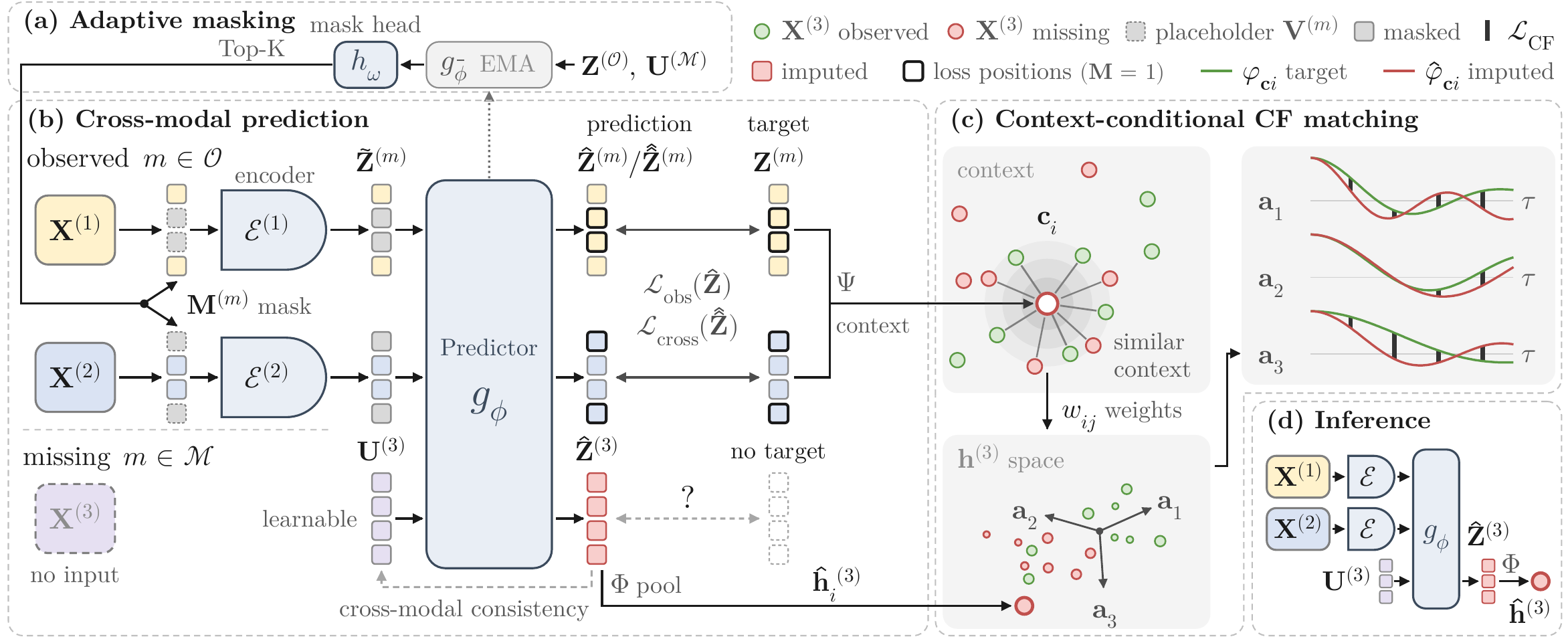}
        \vspace{-1.0em}
        \caption{\textbf{Overview of \ours} (modalities 1 and 2 observed, modality 3 missing).
        \textbf{(a)~Adaptive masking.} The mask head $h_\omega$, guided by the EMA predictor $g_{\bar\phi}$, masks the Top-$K$ tokens of each observed modality (\cref{fig:masking}).
        \textbf{(b)~Cross-modal prediction.} $g_\phi$ predicts the embeddings of all modalities from the masked embeddings $\tilde{\rmZ}\mth$ and the learnable tokens $\rmU\sth{3}$, trained with $\mathcal{L}_{\text{obs}}$ and the cross-modal consistency loss $\mathcal{L}_{\text{cross}}$. The missing modality has no target.
        \textbf{(c)~Context-conditional CF matching.} $\mathcal{L}_{\text{CF}}$ matches the distribution of the imputations to that of the observed embeddings of samples with a similar context $\rvc_i$ (\cref{fig:cf}).
        \textbf{(d)~Inference.} $g_\phi$ imputes $\widehat{\rmZ}\sth{3}$ from unmasked inputs.}
        \label{fig:overview}
        \vspace{-1em}
    \end{figure*}

When some modalities are missing, multimodal models must handle incomplete inputs while still producing reliable predictions. A common strategy is to impute missing values with trivial substitutes (e.g., zeros or learnable parameters), but this approach fails to capture important cross-modal relationships that influence the final prediction. To address this, we propose learning a \emph{representation predictor} $g_\phi$ with parameters $\phi$, which takes encoded representations from observed modalities $\{\rmZ\mth\}_{m\in \obs}$ and
predicts the missing representations $\{\rmZ\mth\}_{m\in\miss}$ leveraging cross-modal interactions. To achieve this, we introduce \ours, a simple yet effective cross-modal learning framework for training the representation predictor. \del{An overview of the framework is shown in Figure~\ref{fig:overview}.}

\subsection{Predicting Missing Representations}
\label{sec:predicting_missing}
To learn the predictor $g_\phi$, we adopt a masked representation learning approach that learns the model by reconstructing the representations from masked inputs~\citep{he2022masked}. Instead of predicting raw signals, we learn the predictor to reconstruct in representation space,  thereby avoiding wasted capacity on reconstructing minor artifacts or low-level details in high-dimensional spaces and encouraging it to focus on capturing semantic content~\citep{assran2023self, bardes2025revisiting, assran2025v}.

The overall training pipeline goes as follows. Given an input $\rmX\oth$, we first apply a mask $\rmM\mth$ to $\rmX\mth$ for each $m\in\obs$. For instance, if the \tth{m} modality were images, the mask may be a binary matrix that masks out some pixels or patches of the images. Then we put the masked input to the encoder $\mathcal{E}\mth$ to get,
\[\label{eq:enc_masked_obs}
\tilde{\rmZ}\mth := [\tilde{\rvz}_1\mth, \dots, \tilde{\rvz}_{L\mth}\mth] = \mathcal{E}\mth\left( \rmX\mth \odot \rev{(1 - \rmM\mth)} + \rmV\mth \odot \rev{\rmM\mth}\right),
\]
where $\rmM\mth \in \{0,1\}^{L\mth}$ is a binary mask \del{with $\rvm\mth_t = 0$ indicating that the \tth{t} token is masked, and $\rmV\mth$ is a learnable placeholder token to be filled for masked positions.} \rev{with $\rvm\mth_t = 1$ indicating that the \tth{t} token is masked (i.e., replaced by the learnable placeholder $\rmV\mth$) and $\rvm\mth_t = 0$ a visible token.} For a missing modality $m \in \miss$, we start from a learnable token $\rvu\mth \in \mathbb{R}^{d_m}$ that is replicated to form $\rmU\mth =
[\rvu\mth, \dots \rvu\mth]^\top \in \mathbb{R}^{L\mth \times d_m}$.

Finally, before putting the representations into the predictor $g_\phi$, for each modality $m$, we augment the representation with a learnable modality embedding $\mathbf{e}\mth \in \mathbb{R}^{d_m}$ as replicated form of $\rmE\mth = [\mathbf{e}\mth,\dots\mathbf{e}\mth]^\top \in \mathbb{R}^{L\mth\times d_m}$ to distinguish between different modalities. We also add sinusoidal positional embeddings $\mathbf{P}\mth \in \mathbb{R}^{L\mth\times d_m}$ to encode position information within each modality. For notational simplicity, we omit these embeddings in subsequent equations, but they are always applied before concatenation. During the training, the predictor $g_\phi$ takes these inputs and predicts the representations from the missing modalities as well as the representations from the unmasked inputs in the observed modalities,
\[\label{eq:enc_recon}
\lefteqn{}
(\widehat{\rmZ}\mth)_{m \in [M]} := g_\phi\Bigl(
\texttt{concat}\bigl(
\{\tilde{\rmZ}\mth\}_{m \in \obs},\{\rmU\mth\}_{m \in \miss}
\bigr)
\Bigr).
\]
In a typical masked representation learning framework, masks are sampled at random from a simple distribution (e.g., a Bernoulli distribution for binary masks), and the model is trained to minimize the discrepancy between $\widehat{\rmZ}\mth$ and the representation $\rmZ\mth$ computed from the unmasked inputs. In our setting, however, two key challenges arise:
\begin{itemize}
\item \textbf{Random masks ignore cross-modal correlations:} In multimodal data, different modalities share common semantic content, giving rise to cross-modal correlations. Rather than masking inputs at random as in single-modality settings, we can exploit these correlations—for example, by designing masks for a specific modality \del{based on information from}\rev{guided by the} other modalities.
\item \textbf{Absence of targets for missing modalities:} Unlike the standard case, we lack ground-truth representations $(\rmZ\mth)_{m \in \miss}$ for missing modalities. Simply skipping learning for these modalities may be ineffective, particularly \del{when the dataset contains a high proportion of missing data}\rev{at high missing ratios}.
\end{itemize}
In the following sections, we describe our method to tackle these challenges.

\subsection{Cross-modal Embedding Prediction Architecture}
\label{sec:architecture}
\subsubsection{Masking the observed modalities}
\begin{wrapfigure}{r}{0.48\linewidth}
    \vspace{0.4em}%
    \centering
    \includegraphics[width=\linewidth]{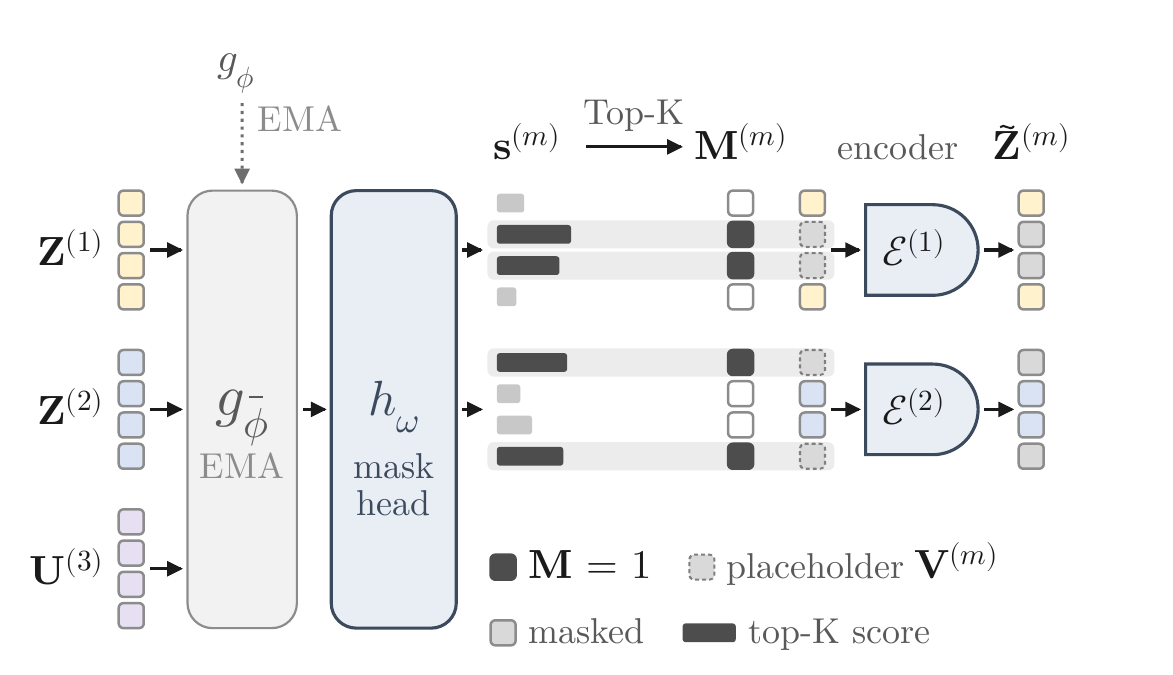}
    \vspace{-1.6em}
    \caption{\textbf{Adaptive cross-modal masking.} The EMA predictor $g_{\bar\phi}$ and the mask head $h_\omega$ score every observed token ($\rvs\mth$), and the Top-$K\mth$ positions form $\rmM\mth$ and are replaced by $\rmV\mth$ before the encoder, giving $\tilde{\rmZ}\mth$.}
    \label{fig:masking}
    \vspace{-1em}
\end{wrapfigure}
A straightforward approach is to train the representation predictor $g_\phi$ to impute missing-modality representations directly from the observed ones. 
However, for truly missing modalities, no uniquely identifiable ground-truth representations exist, making pointwise reconstruction ill-posed. Moreover, representations that are optimal for missing-modality prediction may not coincide with those that support downstream task performance, potentially leading to representation collapse or task-irrelevant features~\citep{balestriero2024learning}.

To obtain a stronger and more stable training signal, we mask inputs from the observed modalities and train $g_\phi$ to predict representations for both observed and missing modalities. This cross-modal embedding prediction strategy discourages trivial solutions, encourages semantically meaningful cross-modal relationships, and provides auxiliary supervision beyond missing-modality prediction.

Nevertheless, naive random masking can be suboptimal because modalities differ in information density and semantic relevance. We therefore learn which portions of the observed modalities should be masked to best support representation prediction for the missing modalities.

\subsubsection{Modality-aware mask prediction}

To determine which parts of the observed modalities to mask, we introduce a \emph{mask predictor} $h_\omega$ with parameters $\omega$. The mask predictor is guided by an exponential moving average (EMA) of the representation predictor parameters $\phi$, which serves as a slowly varying reference, $
\bar\phi \gets \lambda \bar\phi + (1 - \lambda) \mathsf{stopgrad}(\phi),
$
where $\lambda \in [0, 1)$ is the decay coefficient and $\mathsf{stopgrad}(\cdot)$ is the stop gradient operation\del{ blocking the gradient flow}. Using $\bar\phi$, for each observed modality $m \in \obs$, we compute
\[\label{eq:adaptive_mask}
\rvs\mth
&= h_\omega\Bigl(
\bigl[g_{\bar\phi}\bigl(
\texttt{concat}\bigl(
\{\rmZ\sth{m'}\}_{m' \in \obs},
\{\rmU\sth{m'}\}_{m' \in \miss}
\bigr)
\bigr)\bigr]\mth
\Bigr),\\
\mathcal{I}\mth
&= \texttt{TopK}(\rvs\mth, K\mth)
\subseteq \{1,\dots, L\mth\},
\\%
\rvm\mth_t &= \mathbf{1}[t \in \mathcal{I}\mth], \,\,
\rmM\mth = [\rvm\mth_1,\dots, \rvm\mth_{L\mth}],
\]
where \rev{$[\cdot]\mth$ denotes the output tokens of modality $m$,} $\texttt{TopK}(\cdot, K\mth)$ retrieves the token indices with top $K\mth$ activations, $\mathbf{1}[\cdot]$ denotes an indicator function returning one for selected tokens and zero otherwise, and $\rmM\mth := [\rvm\mth_1,\dots, \rvm\mth_{L\mth}]$ is the resulting binary mask. Since the $\texttt{TopK}$ selection and indicator function are non-differentiable, we employ a straight-through estimator (STE)~\citep{bengio2013estimating} to enable gradient flow: the forward pass uses the hard binary mask, while the backward pass propagates gradients through the continuous activation scores $\rvs\mth$ produced by $h_\omega$. With the adaptively determined mask $\rmM\mth$, masked tokens are replaced with learnable placeholders $\rmV\mth$, and the resulting input is \del{passed through the encoder to obtain}\rev{encoded into} $\tilde{\rmZ}\mth$ (cf.\ Section~\ref{sec:predicting_missing}).

\pagebreak%
The key intuition is that the mask predictor estimates which parts of the representations are most important according to the current state of the model. Conceptually, it maps representations into activation signals, where larger values correspond to more informative components. By selectively masking out these important parts and requiring the model to reconstruct them (and simultaneously predict the missing modalities), the representation predictor $g_\phi$ is encouraged to capture essential cross-modal relationships and thus learn more robust representations.

\subsubsection{Multi-objective representation prediction}
Given the representations of the observed modalities $\{\tilde{\rmZ}\mth\}_{m \in \obs}$ computed via \cref{eq:enc_masked_obs}, the representation predictor $g_\phi$ predicts the representations for both observed modalities with unmasked inputs and missing modalities, as specified in \cref{eq:enc_recon}. To train $g_\phi$, we adopt distinct objective functions for observed and missing modalities, which we describe in detail below.

\textbf{Prediction for observed modalities.}
Training for the observed modalities is straightforward, as the ground-truth representations $\rmZ\mth$ for $m \in \obs$ can be computed directly from unmasked data. Although this objective may appear redundant, given that modality-specific encoders are already available, we find it beneficial in practice, as it encourages the representation predictor to more effectively exploit cross-modal correlations. The \del{training} objective for the observed modalities is given by
\[\label{eq:obs_loss}
  \mathcal{L}_{\text{obs}}
= \frac{1}{|\obs|} \sum_{m \in \obs}
   \frac{1}{K\mth}
   \left\| \bigl(\widehat{\rmZ}\mth - \rmZ\mth\bigr) \odot \rmM\mth \right\|_F^2,
\]
where $\Vert\cdot\Vert_F$ denotes the Frobenius norm.

\textbf{Prediction for missing modalities through cross-modal consistency.}
Since ground-truth representations are unavailable for missing modalities, we enforce a \emph{cross-modal consistency} objective: the predicted missing representations should contain sufficient semantic information to support reconstruction of the observed ones. Concretely, we compute
\[\label{eq:cross_modal_pred}
(\doublehat{\rmZ}\mth)_{m \in [M]} := g_\phi\Bigl(
\texttt{concat}\bigl(
\{\textcolor{ObsColor}{\tilde{\rmZ}^{\prime\scaleto{(m)}{5.5pt}}}\}_{m \in \obs},
\{\textcolor{PredColor}{\widehat{\rmZ}\mth}\}_{m \in \miss}
\bigr)
\Bigr)
\]
that is, the representations predicted with the missing part replaced by the predicted missing representations {\color{PredColor} $\widehat{\rmZ}\mth$}. Also, for the representation ${\color{ObsColor}\tilde{\rmZ}^{\prime\scaleto{(m)}{5.5pt}}}$, \del{we use \emph{higher} masking ratio (i.e., smaller $K\mth$) than the one used for $\mathcal{L}_\text{obs}$}\rev{we mask a larger fraction of tokens, $K^{\prime\scaleto{(m)}{5.5pt}}/L\mth$, than for $\mathcal{L}_\text{obs}$}, encouraging $g_\phi$ to rely more on the predicted missing representations. We then compare the reconstructed outputs $(\doublehat{\rmZ}\mth)_{m\in\obs}$ against the ground-truth from the unmasked \del{observed} data:
\[\label{eq:cross_loss}
\mathcal{L}_\text{cross} = \frac{1}{|\obs|}
\sum_{m\in\obs} \frac{1}{K^{\prime\scaleto{(m)}{5.5pt}}}
\left\Vert \Big(\doublehat{\rmZ}\mth - \rmZ\mth\Big) \odot \rmM^{\prime\scaleto{(m)}{5.5pt}}\right\Vert_F^2.
\]
By minimizing this loss, the model is driven to produce missing representations that are semantically consistent with the observed ones, enabling reliable cross-modal reconstruction.

\subsection{Context-Aware Conditional Distribution Alignment}
\label{sec:context_cf}
While the cross-modal consistency objective ($\mathcal{L}_{\text{cross}}$) enforces semantic alignment across modalities, it does not explicitly constrain the distributional geometry of the representations. For example, in \cref{eq:cross_modal_pred}, the representation predictor may rely only weakly on the reconstructed missing representations ${\color{PredColor}\widehat{\rmZ}\mth}$, instead depending primarily on the partially observed inputs ${\color{ObsColor}\tilde{\rmZ}^{\prime\scaleto{(m)}{5.5pt}}}$. Although we prevent this behavior by increasing the masking ratio for ${\color{ObsColor}\tilde{\rmZ}^{\prime\scaleto{(m)}{5.5pt}}}$, the predictor may still degenerate, leading to representation collapse.
To address this, we introduce a framework that aligns predictions to a dynamic \emph{empirical conditional distribution} derived from contextually similar samples.

\paragraph{Feature pooling and context aggregation.}
Since different modalities possess varying sequence lengths and feature dimensions, comparing them directly is infeasible. We thus map them into a shared semantic space via modality-specific transformations.
For all $m \in [M]$, we define a \emph{modality-specific pooling} $\Phi\mth: \mathbb{R}^{L\mth \times d_{m}} \to \mathbb{R}^d$ that transforms the variable-length sequence $\rmZ\mth$ into a fixed-dimensional \emph{pooled representation} $\rvh\mth$:
\begin{equation}
    \rvh\mth = \Phi\mth(\rmZ\mth), \quad
    \widehat{\rvh}\mth = \Phi\mth(\widehat{\rmZ}\mth).
\end{equation}
To aggregate the variable-sized set of observed pooled representations into a fixed-dimensional \emph{context vector} $\rvc \in \mathbb{R}^d$, we employ a permutation-invariant set encoder $\Psi$. Specifically, we prepend a learnable query token $\rvq \in \mathbb{R}^d$ to the set $\{\rvh\mth\}_{m \in \obs}$ and process the resulting sequence through a Transformer encoder:
\begin{equation}
    \rvc = \Psi\bigl(\rvq,\, \{\rvh\mth\}_{m \in \obs}\bigr),
\end{equation}
where $\Psi$ is a permutation-invariant set encoder that summarizes the available modalities via attention with a learnable query. This attention-based aggregation adaptively weights each modality's contribution depending on the available modality configuration, unlike simple mean pooling which treats all observed modalities equally regardless of the observation pattern.

\paragraph{Context-aware empirical target.}
We assume that the encoders together with the pooling operators induce (for fixed model parameters) a coherent joint distribution
$P(\rvc,\rvh\mth) = P(\rvh\mth\mid \rvc) P(\rvc)$,
and we treat the resulting pairs $\{(\rvh\mth_i,\rvc_i)\}_{i=1}^N$ computed from the dataset as samples from this distribution.
Fix a modality $m$ \rev{and a minibatch $\gB\subseteq[N]$,} and let $B_m\subseteq \gB$ denote the \del{index set of }samples \rev{in $\gB$ }for which modality $m$ is observed. For a query sample $i$ missing modality $m$, we use kernel regression in the context space to estimate conditional expectations of the form
$\mathbb{E}[f(\rvh^{(m)})\mid \rvc=\rvc_i]$.
Concretely, for any test function $f:\mathbb{R}^d\to\mathbb{C}$, we define the Nadaraya--Watson (NW) estimator
\[\label{eq:nw_general}
\mathbb{E}^{\mathrm{NW}}_{B_m}\bigl[f(\rvh\mth)\mid\rvc_i\bigr] := \sum_{j\in B_m} \underbrace{\frac{\kappa(\rvc_i,\rvc_j)}{\sum_{j'\in B_m}\kappa(\rvc_i,\rvc_{j'})}}_{:=w_{ij}\mth}\, f(\rvh\mth_j),
\]
where $\kappa(\rvc_i, \rvc_j) = \text{exp}({-\frac{\Vert\rvc_i - \rvc_j\Vert^2}{2\sigma^2}})$. 
To prevent degenerate solutions that collapse the context geometry, we detach the weights $w_{ij}\mth$ from the computation graph, i.e.,
$w^{(m)}_{ij}\leftarrow\mathsf{stopgrad}(w^{(m)}_{ij})$.

\paragraph{Conditional characteristic-function target.}
We instantiate \cref{eq:nw_general} with the complex exponential test function
$\exp(\mathrm{i}\tau\,\rva^\top \rvh)$ for a frequency \del{$\tau > 0$}\rev{$\tau \in \mathbb{R}$} and a projection vector $\rva \in \mathbb{R}^d$
so that $\mathbb{E}[\exp(\mathrm{i}\tau\,\rva^\top \rvh^{(m)})\mid \rvc]$
is the conditional characteristic function (CF) of $P(\rvh^{(m)}\mid \rvc)$.
This yields the NW target CF for query context $\rvc_i$:
\[
\varphi\mth_{\rvc_i}(\tau,\rva)
:=
\sum_{j\in B_m} w^{(m)}_{ij}\,\exp\!\big(\mathrm{i}\tau\,\rva^\top \rvh^{(m)}_j\big).
\label{eq:nw_cf_target}
\]

\paragraph{Cross-modal CF matching.}
Let $B_m^c=\gB\setminus B_m$ denote the set of samples for which modality $m$ is missing (including the query sample $i$), and let $\widehat{\rvh}\mth_{j}$ be the pooled representation predicted for modality $m$ on sample $j\in B_m^c$.
Using these predicted features, we analogously form an NW estimate of the conditional CF:
\[
\widehat{\varphi}\mth_{\rvc_i}(\tau, \rva) := \sum_{i' \in B_m^c} \widehat{w}_{ii'}\mth \exp\big(\mathrm{i}\tau\rva^\top \widehat{\rvh}\mth_{i'}\big),
\]
where $\widehat{w}_{ii'}\mth$ is defined as in \cref{eq:nw_general}, but normalized over the index set $B_m^c$.

We regularize the predicted representations by matching the observed-side estimator $\varphi\mth_{\rvc_i}$ to the predicted-side estimator $\widehat{\varphi}\mth_{\rvc_i}$, which encourages the conditional distribution of $\widehat{\rvh}\mth$ given $\rvc$ to align with that of $\rvh\mth$ and mitigates representation collapse. Specifically, we define the following CF matching regularizer, which can be viewed as a cross-modal analogue of the SIGReg objective based on Epps--Pulley test functions~\citep{balestriero2025}:
\[\label{eq:cf_matching_loss}
    \mathcal{L}\mth_{\text{CF}}
    =  \rev{\frac{1}{|B_m^c|}\sum_{i\in B_m^c}} \sum_{\ell,k=1}^{N_a, N_\tau} \frac{\bigl| \varphi\mth_{\rvc_i}(\tau_k, \rva_\ell) - \widehat\varphi\mth_{\rvc_i}(\tau_k, \rva_\ell)\bigr|^2}{N_a N_\tau}.
\]
Here we average discrepancies over $N_a$ random projections $\{\rva_\ell\}_{\ell=1}^{N_a}$ and $N_\tau$ sampled frequencies $\{\tau_k\}_{k=1}^{N_\tau}$\rev{, as well as over the query samples $i\in B_m^c$ missing modality $m$}.
\rev{\cref{fig:cf} in Appendix~\ref{app:cf_impl} illustrates both estimators on a minibatch.}
The total CF regularization over all missing modalities is then given by $\mathcal{L}_{\text{CF}} = \frac{1}{|\miss|}\sum_{m \in \miss} \mathcal{L}\mth_{\text{CF}}$.

We treat $\mathcal{L}_{\text{CF}}$ as a task-coupled structural regularizer rather than as recovery of an external conditional law. Because the context, kernel geometry, and predictor are learned jointly, the NW estimator does not in general yield a consistent estimate of $P(\rvh^{(m)}\mid\rvc)$. Its role is to encourage examples with similar observed contexts to receive similarly distributed predicted representations, which \del{prevents collapse} \rev{mitigates representation collapse} and improves downstream robustness.

\paragraph{Practical estimator details.}
\del{We exclude the query index $i$ from $B_m^c$ when forming $\widehat{\varphi}\mth_{\rvc_i}$ to avoid trivial self-matching, and we skip the CF term for any minibatch in which $|B_m|=0$.} \rev{Consistent with the definition of $B_m^c$ above, the query index $i$ is included in the predicted-side estimator $\widehat{\varphi}\mth_{\rvc_i}$. We skip the CF term for any minibatch in which $|B_m|=0$.} \del{The bandwidth $\sigma$ is set per minibatch as the median of pairwise distances $\Vert\rvc_i-\rvc_j\Vert$ rather than tuned as a hyperparameter.} \rev{Since the context vectors are $\ell_2$-normalized, we use a fixed bandwidth $\sigma=1.0$ for all main results and report an adaptive per-minibatch median rule in Appendix~\ref{app:cf_reliability}.} With \del{minibatch sizes used in our experiments}\rev{our minibatch sizes}, $|B_m|$ is typically several samples, which \del{is sufficient}\rev{suffices} for a low-frequency CF target.
As highlighted by \citet{balestriero2025}, CF-based matching can offer improved geometric stability compared to density-based divergences, and in the following proposition we show that the gradient of \cref{eq:cf_matching_loss} is naturally bounded.

\begin{proposition}[Gradient Boundedness] \label{prop:stability}
Let $\|\rva_\ell\|_2 = 1$ be unit projection directions. The gradient of $\mathcal{L}\mth_{\text{CF}}$ with respect to the prediction $\widehat{\rvh}$ is bounded in terms of the sampled frequencies. Specifically, $\|\nabla_{\widehat{\rvh}} \mathcal{L}\mth_\text{CF}\|_2 \le 4\max\limits_k |\tau_k|$.
\end{proposition}

This bound arises because the characteristic function maps data to the unit circle in the complex plane, inherently limiting the gradient magnitude regardless of the density steepness. \del{This property ensures a smooth optimization landscape free from gradient explosion} \rev{The bound is independent of the context distribution and the kernel bandwidth} (see Appendix~\ref{app:proofs} for the proof).
\subsection{Multimodal Fusion and Task Prediction}

After obtaining the complete set of multimodal representations—comprising observed representations $\rvh\mth_i$ for $m \in \obs$ and predicted representations $\widehat{\rvh}\mth_i$ for $m \in \miss$—we aggregate them for the final task prediction.
Since the pooled representations $\rvh$ provide a fixed-dimensional summary of each modality, they can be directly concatenated:
\begin{equation}
    \rvh^{\text{fused}}_i = \texttt{concat}\left(
    \{\rvh\mth_i\}_{m \in \obs},
    \{\widehat{\rvh}\mth_i\}_{m \in \miss}
    \right).
\end{equation}
The fusion module $f_\psi$ then maps this fused vector to the final prediction $\hat{y}_i = f_\psi(\rvh^{\text{fused}}_i)$.
The \del{task-specific loss $\mathcal{L}_{\text{task}}$ employs cross-entropy for classification tasks and mean squared error for regression tasks}\rev{task loss $\mathcal{L}_{\text{task}}$ is cross-entropy for classification and mean squared error for regression}.

\paragraph{Overall objective.}
The proposed \del{context-aware}\rev{context-conditional} distribution alignment term is applied to missing modalities and added to the original training objective:
\begin{equation}\label{eq:total_loss}
    \mathcal{L} = \mathcal{L}_{\text{task}} + \alpha \mathcal{L}_{\text{obs}} + \beta \mathcal{L}_{\text{cross}} + \gamma 
    \mathcal{L}_{\text{CF}},
\end{equation}
where $\alpha$, $\beta$, and $\gamma$ control the strength of each loss term.
This objective encourages predicted missing representations to match the \emph{context-conditional} distribution of representations obtained from actual observations, thereby mitigating representation collapse while preserving contextual diversity.

\section{Experiments}

\subsection{Synthetic Multimodal Experiments}

\begin{figure*}[t]
\centering
\begin{minipage}[t]{0.42\linewidth}
    \vspace{0pt}
    \centering
    \includegraphics[width=\linewidth]{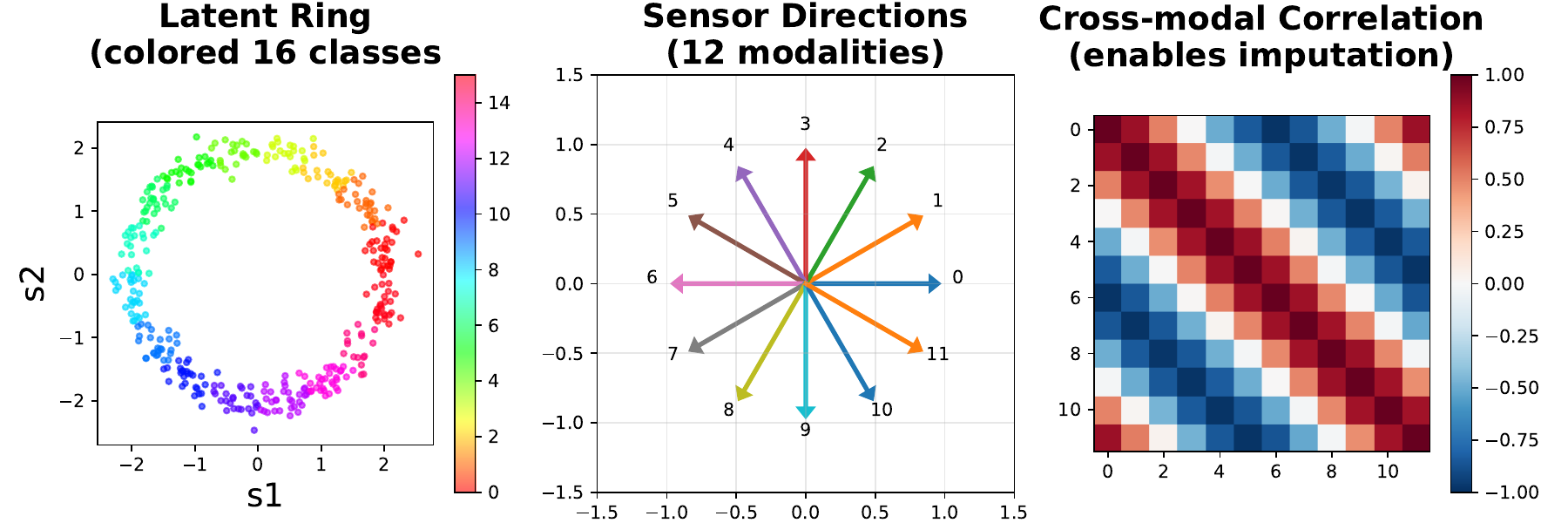}\\[-1mm]
    {\footnotesize (a) Data generation setup.}
    \vspace{2mm}
    \includegraphics[width=\linewidth]{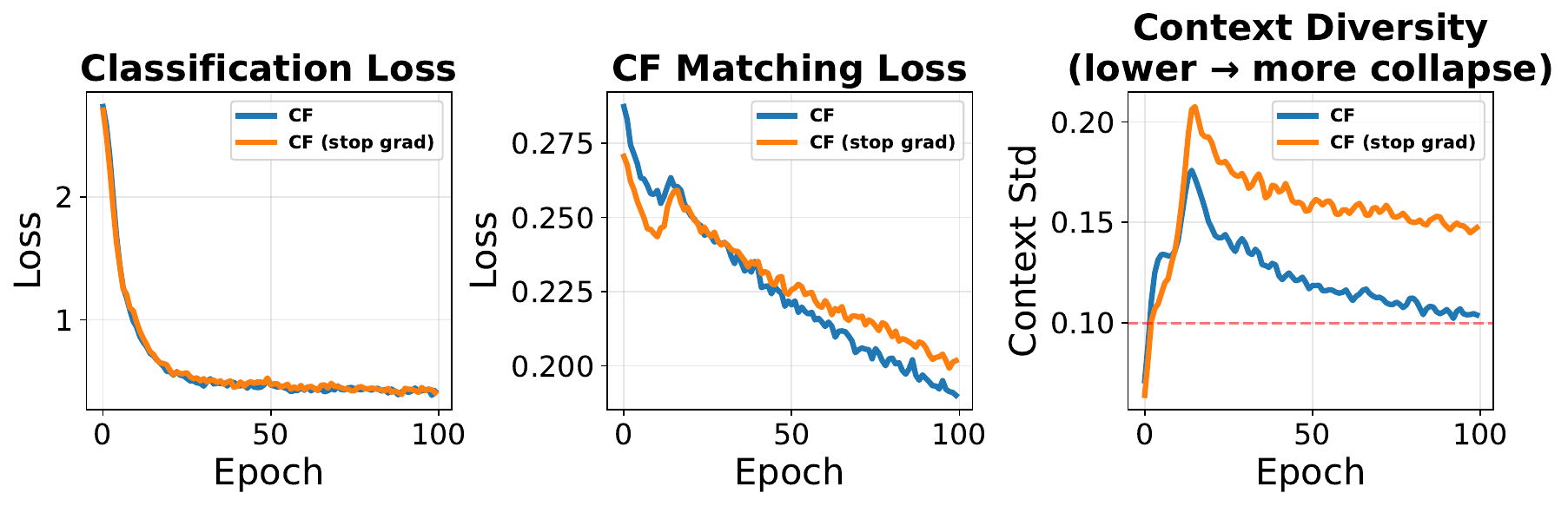}\\[-1mm]
    \vspace{-0.5em}
    {\footnotesize (b) Context collapse analysis.}
\end{minipage}%
\hfill%
\begin{minipage}[t]{0.55\linewidth}
    \vspace{0pt}
    \centering
    \includegraphics[width=\linewidth]{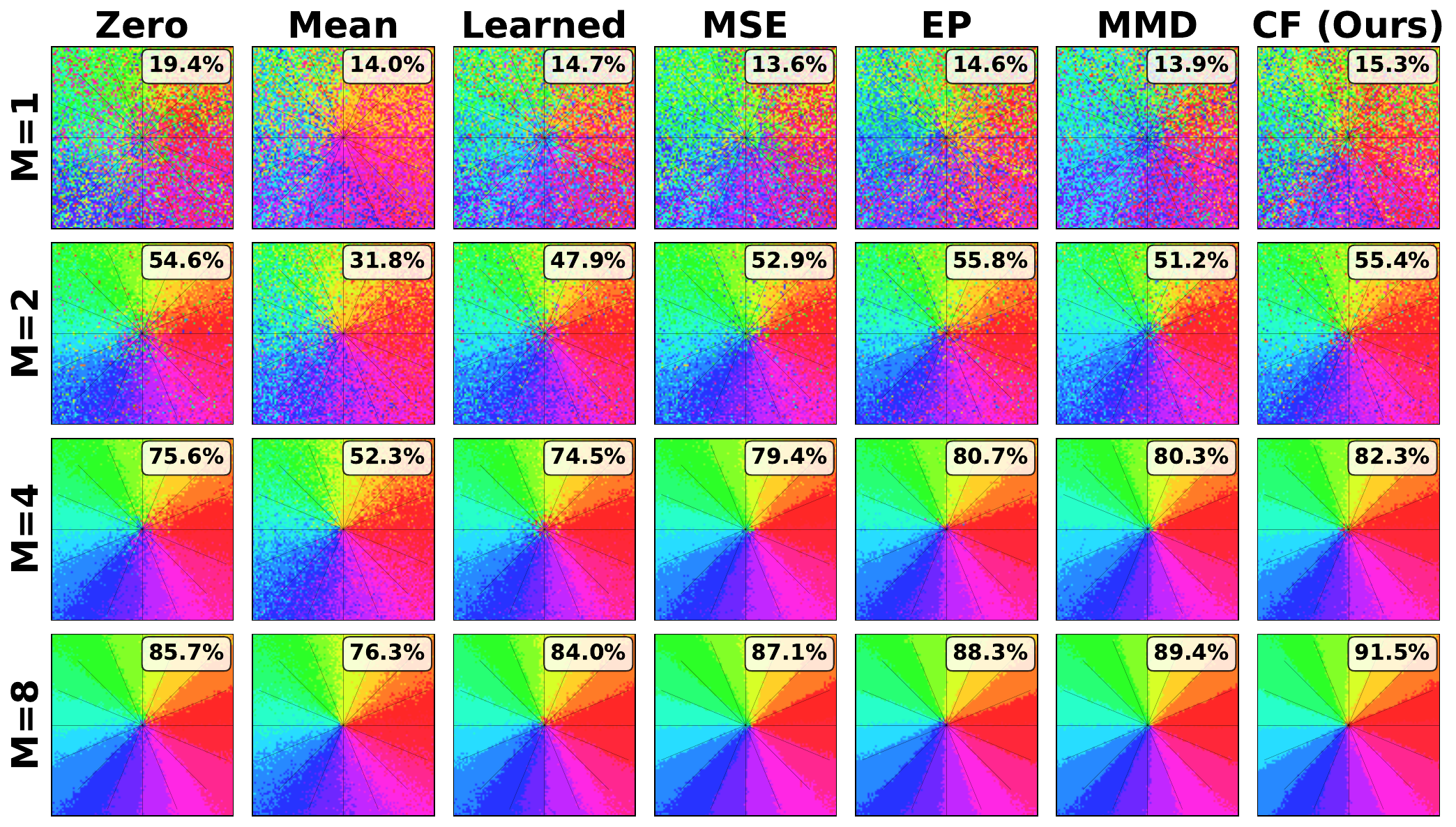}\\[-1mm]
    {\footnotesize (c) Decision boundaries across strategies and observed $M$ modalities.}
\end{minipage}  
\vspace{-2mm}
\caption{\textbf{Synthetic experiment.} \textbf{(a)} Ring-structured latent data with 12 projected modalities. \textbf{(b)} Stop-gradient prevents context collapse in CF matching. \textbf{(c)} Decision boundaries across fill strategies with $M\in\{1,2,4,8\}$ observed modalities. CF (Ours) yields the most coherent boundaries.}
\label{fig:synthetic}
\vspace{-1em}
\end{figure*}

To isolate the behavior of missing-modality prediction strategies, we design a controlled synthetic experiment with a ring-structured latent space and \del{$M{=}12$}\rev{12} projected modalities (Figure~\ref{fig:synthetic}). \del{The class label is determined by the latent angle, and accuracy is measured as the number of observed modalities varies.}\rev{The latent angle determines the class label, and we report accuracy against the number of observed modalities.}

Figure~\ref{fig:synthetic}(c) compares Zero, Mean, Learned token, supervised MSE, marginal EP, marginal MMD, and our context-conditional CF matching. CF produces the most coherent decision boundaries and achieves the \del{strongest}\rev{highest average} accuracy, especially at moderate numbers of observed modalities. Static fill strategies yield fragmented boundaries, while MSE and marginal MMD underperform because they lack context-conditioned distributional consistency. Figure~\ref{fig:synthetic}(b) further shows that CF matching without stop-gradient collapses the context representation, whereas our stop-gradient formulation preserves context diversity. Full details are in Appendix~\ref{app:synthetic_details}.

\subsection{Datasets and Experimental Setup}
\vspace{-0.5em}
\textbf{Multimodal MIMIC Dataset and Tasks.} We utilize the MIMIC-IV and MIMIC-CXR databases~\citep{johnson2023mimic, johnson2024mimic} with three complementary modalities: structured time-series EHR, chest X-ray images (CXR), and \del{clinical text reports}\rev{radiology reports} (TXT). Our cohort follows the MedFuse protocol~\citep{hayat2022medfuse}, built on the Harutyunyan clinical time-series benchmark~\citep{harutyunyan2019multitask}. EHR measurements are hourly discretized with carry-forward imputation and observation masks. CXR studies are linked to ICU stays at the patient level, and radiology reports are paired one-to-one with CXR studies.\rev{ Discharge summaries and nursing notes are not used.} The fully paired subset is used for controlled missing-modality experiments. The partially paired cohort, in which roughly 74\% of ICU stays do not have a paired CXR, is used for evaluation under naturally observed modality absence. We evaluate on three clinical prediction tasks: (1) \emph{in-hospital mortality} (binary classification), (2) \emph{length-of-stay} (regression), and (3) \emph{phenotyping} (multi-label classification of 25 conditions).\rev{ For mortality and length-of-stay, inputs are restricted to the first 48 hours after ICU admission.} Dataset statistics and detailed configurations are provided in Appendix~\ref{app:dataset_details}. \rev{Beyond the clinical setting, we additionally evaluate on CMU-MOSEI, a multimodal sentiment benchmark with audio, language, and vision modalities (Section~\ref{sec:mosei}).}
\vspace{-0.5em}

\subsection{Baselines}
\vspace{-0.5em}

We compare \ours\ against \del{10}\rev{11} missing-modality baselines spanning meta-learning, contrastive learning, disentanglement, imputation, mixture-of-experts, \del{and} partial-information decomposition\rev{, and multimodal VAE} approaches: SMIL~\citep{ma2021smil}, MUSE~\citep{wu2024multimodal}, ShaSpec~\citep{wang2023multi}, DRIM~\citep{robinet2024drim}, M3Care~\citep{zhang2022m3care}, DiCMoR~\citep{wang2023distribution}, FuseMoE~\citep{han2024fusemoe}, Flex-MoE~\citep{yun2024flexmoe}, SimMLM~\citep{li2025simmlm}, \del{and} Robult~\citep{nguyen2025robult}\rev{, and MMVM-VAE~\citep{sutter2024unity}}. We also adapt M3-JEPA~\citep{lei2025m3jepa} as a cross-modal representation learning baseline. Methods requiring discrete labels are excluded from length-of-stay prediction. Adaptation \del{and hyperparameter }details are in Appendix~\ref{app:baseline_details}.

\vspace{-0.5em}
\subsection{Implementation Details}
\vspace{-0.5em}
\textbf{Model Architecture.} For MIMIC-IV, we employ domain-specific encoders: a Transformer encoder for structured EHR time-series data, SigLIP2~\citep{tschannen2025siglip} for chest X-ray images, and CXR-BERT~\citep{boecking2022making} for \del{clinical text reports}\rev{radiology reports}. The vision and text encoders are initialized from publicly available pretrained weights, while the EHR encoder is trained from scratch. All components are trained end-to-end \del{without a separate pretraining stage}\rev{after a shared CXR encoder warm start (Appendix~\ref{app:implementation_details})}. The representation predictor $g_\phi$ \del{and mask predictor $h_\omega$ are}\rev{is} implemented as \del{multi-layer Transformers}\rev{a multi-layer Transformer} with hidden dimension 256\rev{, and the mask predictor $h_\omega$ is a scoring head on the outputs of its EMA copy $g_{\bar\phi}$}. The fusion module $f_\psi$ is a single-layer Transformer that aggregates multimodal representations for final prediction. 

\textbf{Training Configuration.} We train all models end-to-end with Adam and early stopping. \del{The predictor $g_\phi$ and mask predictor $h_\omega$ are multi-layer Transformers with hidden dimension 256, and the fusion module $f_\psi$ is a single-layer Transformer.} Loss weights, learning rates, \del{masking ratios,} EMA decay, and other training details are reported in Appendix~\ref{app:implementation_details}\rev{, and the default mask ratios in Appendix~\ref{app:masking_sensitivity}}.

\textbf{Missing Modality Protocol.} On the fully paired subset, we simulate missing scenarios during training. Each training batch is composed of equal proportions (1/3 each) of three conditions: all modalities present, exactly one modality missing, and exactly two modalities missing. For evaluation\rev{ at missing ratio $r$, a fraction $r$ of test samples has missing modalities, split equally between} \del{, we balance} partial missing (one modality absent\del{, 50\% of test samples}) and severe missing (two modalities absent\del{, 50\%}) scenarios\rev{, and the rest are complete. Main results use $r=50\%$}. On the partially paired cohort, models receive the modalities that are naturally available for each patient without applying simulated modality drops. All results are averaged over five runs with different seeds. Full protocol details are in Appendix~\ref{app:dataset_details}.

\subsection{Clinical Prediction Results on Multimodal MIMIC Data}

\begin{figure*}[t]
\centering
\begin{minipage}[c]{0.60\textwidth}
\centering
\captionof{table}{Performance comparison across three clinical tasks at 50\% missing modality ratio on Multimodal MIMIC Benchmark. We report mean$\pm$std across five runs. \textsuperscript{$\dagger$}Excluded from LoS due to discrete label requirements. Best in \textbf{bold}, second best \underline{underlined}.}
\label{tab:main}
\begin{adjustbox}{max width=\textwidth}
\begin{tabular}{l cc cc cc}
\toprule
& \multicolumn{2}{c}{\textbf{In-hospital Mortality}} & \multicolumn{2}{c}{\textbf{Phenotyping}} & \multicolumn{2}{c}{\textbf{Length-of-Stay}} \\
\cmidrule(lr){2-3} \cmidrule(lr){4-5} \cmidrule(lr){6-7}
\textbf{Method} & AUROC {\small($\uparrow$)} & AUPRC {\small($\uparrow$)} & AUROC {\small($\uparrow$)} & AUPRC {\small($\uparrow$)} & MAE {\small($\downarrow$)} & $\kappa$ {\small($\uparrow$)} \\
\midrule
\multicolumn{7}{l}{\textit{Missing modality methods}} \\
SMIL & \res{78.4}{1.7} & \res{43.4}{4.9} & \res{\underline{70.5}}{0.4} & \res{41.6}{0.3} & \res{76.4}{0.8} & \res{23.7}{2.3} \\
MUSE\textsuperscript{$\dagger$} & \res{77.5}{1.4} & \res{44.8}{2.1} & \res{68.7}{0.5} & \res{39.8}{0.6} & -- & -- \\
ShaSpec & \res{77.6}{4.1} & \res{42.5}{7.2} & \res{68.0}{1.0} & \res{38.0}{1.3} & \res{77.8}{0.3} & \res{18.6}{6.9} \\
M3Care & \res{78.1}{1.1} & \res{46.8}{1.4} & \res{69.0}{0.4} & \res{39.3}{1.1} & \res{\underline{74.8}}{1.3} & \res{26.1}{1.9} \\
DRIM & \res{78.7}{1.6} & \res{47.7}{4.0} & \res{69.3}{0.6} & \res{41.1}{1.4} & \res{76.2}{1.6} & \res{25.7}{1.8} \\
DiCMoR\textsuperscript{$\dagger$} & \res{77.3}{1.0} & \res{47.1}{2.5} & \res{70.0}{0.0} & \res{42.2}{0.2} & -- & -- \\
FuseMoE & \res{78.6}{0.6} & \res{47.6}{2.1} & \res{\underline{70.5}}{0.4} & \res{\underline{42.5}}{0.3} & \res{75.4}{2.1} & \res{\underline{27.7}}{0.5} \\
\rev{Flex-MoE} & \rev{\res{79.6}{1.2}} & \rev{\res{\underline{48.5}}{2.8}} & \rev{\res{69.5}{0.7}} & \rev{\res{40.2}{0.7}} & \rev{\res{75.7}{1.8}} & \rev{\res{26.8}{3.7}} \\
SimMLM & \res{78.6}{1.2} & \res{46.9}{1.5} & \res{64.8}{0.5} & \res{34.7}{1.2} & \res{88.8}{5.9} & \res{16.0}{6.0} \\
Robult & \res{78.5}{2.3} & \res{44.5}{2.9} & \res{67.6}{0.5} & \res{38.2}{0.8} & \res{76.7}{0.8} & \res{20.7}{4.7} \\
\rev{MMVM-VAE} & \rev{\res{\underline{79.8}}{0.3}} & \rev{\res{47.8}{0.5}} & \rev{\res{68.9}{0.7}} & \rev{\res{38.0}{1.0}} & \rev{\res{78.1}{0.2}} & \rev{\res{23.5}{0.8}} \\
\midrule
\multicolumn{7}{l}{\textit{Cross-modal representation learning}} \\
M3-JEPA & \res{76.4}{2.2} & \res{43.7}{2.4} & \res{64.2}{0.4} & \res{34.2}{0.8} & \res{83.5}{1.1} & \res{17.2}{3.3} \\
\midrule
\rowcolor{gray!15}
\textbf{\ours} (Ours) & \res{\textbf{81.1}}{0.6} & \res{\textbf{50.6}}{2.0} & \res{\textbf{70.8}}{0.3} & \res{\textbf{42.8}}{0.4} & \res{\textbf{72.9}}{0.7} & \res{\textbf{30.2}}{3.6} \\
\bottomrule
\end{tabular}
\end{adjustbox}
\end{minipage}%
\hfill
\begin{minipage}[c]{0.38\textwidth}
\centering
\captionof{table}{Ablation on loss components (mortality, 50\% missing).}
\label{tab:loss_ablation}
\begin{adjustbox}{max width=\textwidth}
    \begin{tabular}{ccc cc}
    \toprule
    $\mathcal{L}_\text{obs}$ & $\mathcal{L}_\text{cross}$ & $\mathcal{L}_\text{CF}$ & AUROC {\small($\uparrow$)} & AUPRC {\small($\uparrow$)} \\
    \midrule
     \ckmark & \xmark & \xmark & \res{78.8}{0.8} & \res{43.7}{1.3} \\
     \ckmark & \ckmark & \xmark & \res{79.5}{0.7} & \res{46.2}{1.5} \\
     \ckmark & \xmark & \ckmark & \res{80.3}{0.9} & \res{48.1}{1.8} \\
     \rev{\xmark} & \rev{\ckmark} & \rev{\ckmark} & \rev{\res{80.5}{0.7}} & \rev{\res{48.8}{1.6}} \\
    \rowcolor{gray!15}
     \ckmark & \ckmark & \ckmark & \res{\textbf{81.1}}{0.6} & \res{\textbf{50.6}}{2.0} \\
    \bottomrule
    \end{tabular}
\end{adjustbox}
\vspace{4mm}
\captionsetup{position=top}%
\captionof{table}{Ablation on masking strategies (mortality, 50\% missing).}
\label{tab:masking_ablation}
\begin{adjustbox}{max width=\textwidth}
    \begin{tabular}{l cc}
    \toprule
    \textbf{Masking Strategy} & AUROC {\small($\uparrow$)} & AUPRC {\small($\uparrow$)} \\
    \midrule
    No Masking & \res{79.2}{0.9} & \res{45.3}{1.6} \\
    Random Masking & \res{79.6}{0.8} & \res{46.5}{1.5} \\
    Block Masking & \res{79.9}{0.7} & \res{47.2}{1.4} \\
    \rev{Learned (no EMA)} & \rev{\res{79.5}{1.0}} & \rev{\res{46.0}{1.5}} \\
    \rev{Learned (no cross-modal)} & \rev{\res{80.6}{0.8}} & \rev{\res{48.8}{1.4}} \\
    \rowcolor{gray!15}
    Cross-modal Masking (Ours) & \res{\textbf{81.1}}{0.6} & \res{\textbf{50.6}}{2.0} \\
    \bottomrule
    \end{tabular}
\end{adjustbox}
\end{minipage}
\vspace{-0.5em}
\end{figure*}

\begin{figure*}[t]
\centering
\includegraphics[width=\linewidth]{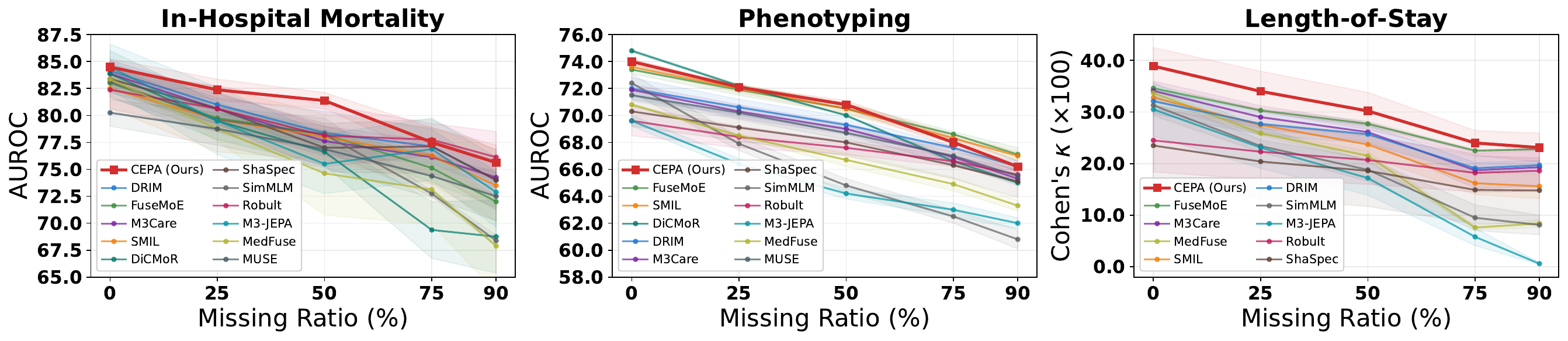}
\vspace{-5mm}
\caption{Performance degradation across missing ratios (0\%--90\%) on the multimodal MIMIC clinical tasks. \ours\ retains the most consistent advantage in the practical $25$--$50\%$ regime, while at $90\%$ missing all methods converge toward a single-modality information bottleneck.}
\label{fig:missing_ratio}
\vspace{-2em}
\end{figure*}

\textbf{Main results.} Table~\ref{tab:main} shows that \ours\ \del{consistently outperforms all baselines across tasks and metrics} \rev{achieves the best mean performance on all three tasks, and the improvement over the strongest baseline for each metric is statistically significant in a seed-paired test for every metric except length-of-stay $\kappa$ (paired $p$-values and $95\%$ confidence intervals in Appendix~\ref{app:significance})}. Existing methods that model cross-modal relationships, such as \del{DRIM and FuseMoE}\rev{FuseMoE and Flex-MoE}, are among the stronger baselines, but they do not enforce distributional consistency for predicted missing representations. By using context-conditional CF matching, \ours\ yields consistent gains across classification and regression tasks. Additional comparisons with Complete-Data, Zero-Fill, Available-Only, and HAIM-MIMIC-MM baselines \del{are provided in Appendix~\ref{app:performance_bounds} and Appendix~\ref{app:haim}}\rev{are in Appendix~\ref{app:performance_bounds} and Appendix~\ref{app:haim}}.

\begin{wraptable}{r}{0.42\linewidth}
\vspace{-1em}
\centering
\caption{Evaluation under natural MIMIC missingness on in-hospital mortality task.}
\label{tab:natural_missingness}
\scriptsize
\setlength{\tabcolsep}{4pt}
\renewcommand{\arraystretch}{0.95}
\begin{adjustbox}{max width=\linewidth}
\begin{tabular}{l c}
\toprule
\textbf{Method} & AUROC {\small($\uparrow$)} \\
\midrule
DRIM & \res{83.3}{0.2} \\
FuseMoE & \res{83.6}{0.6} \\
Flex-MoE & \res{84.4}{0.4} \\
\rowcolor{gray!15}
\textbf{\ours} (Ours) & \res{\textbf{85.1}}{0.5} \\
\bottomrule
\end{tabular}
\end{adjustbox}
\vspace{-3mm}
\end{wraptable}
\textbf{Robustness under severe missing ratios.} Figure~\ref{fig:missing_ratio} shows that \ours\ maintains strong performance up to $50\%$ missing, where context-conditional CF alignment yields the most consistent advantage. At $90\%$ missing, all methods converge toward a single-modality information bottleneck and the gap narrows.
\vspace{-0.3em}

\textbf{Natural missingness.} \del{Unlike the controlled MCAR protocol, real clinical modality availability is often informative of patient state. We therefore evaluate on the partially paired cohort, where roughly 74\% of ICU stays naturally lack CXR and paired reports. Table~\ref{tab:natural_missingness} shows that \ours\ outperforms DRIM, FuseMoE, and Flex-MoE under this MNAR-like setting, indicating that its gains transfer beyond uniform synthetic masking.} \rev{Unlike the controlled protocol, where modalities are dropped at random, this cohort preserves the modality availability observed in the data. Because TXT is the radiology report of the paired CXR study, the two are jointly present or absent, giving two observation patterns: EHR-only (roughly 74\% of ICU stays) and all three modalities (EHR, CXR, and TXT). This availability pattern may reflect clinical ordering decisions and institutional workflow and is not generated by our random-removal mechanism. Table~\ref{tab:natural_missingness} reports in-hospital mortality in this setting, where \ours\ outperforms DRIM, FuseMoE, and Flex-MoE.}

\pagebreak%
\textbf{Masking strategy ablation.} Random and block masking improve over no masking \rev{(Table~\ref{tab:masking_ablation})}, but our cross-modal masking yields the largest gain (+1.9 AUROC, +5.3 AUPRC), \del{confirming}\rev{suggesting} that data-driven masks help capture meaningful inter-modal dependencies. \rev{Removing EMA guidance or cross-modal conditioning from the learned selection reduces this gain.}

\vspace{-0.3em}
\textbf{Loss ablation.} Table~\ref{tab:loss_ablation} shows that adding $\mathcal{L}_{\text{cross}}$ and $\mathcal{L}_{\text{CF}}$ progressively improves performance, with the full objective performing best. The larger gain from $\mathcal{L}_{\text{CF}}$ indicates that context-conditional distribution alignment provides stronger supervision than pointwise cross-modal reconstruction. Additional alignment and representation diagnostics are in Appendix~\ref{app:alignment_ablation} and Appendix~\ref{app:repr_diagnostics}.

\vspace{-0.3em}
\textbf{Additional analyses.} Qualitative results for learned masks and predicted representations, along with computational cost measurements, are provided in Appendix~\ref{app:additional_analyses}.

\rev{\subsection{Multimodal Sentiment Prediction Results on CMU-MOSEI}
\label{sec:mosei}
We also evaluate \ours\ on CMU-MOSEI, a multimodal sentiment benchmark with audio, language, and vision modalities, under the common incomplete-modality protocol over every subset of observed modalities, across five seeds. All methods use the same feature cache, encoder initialization, data split, and missing-pattern assignments. Table~\ref{tab:mosei_main} reports the average over the seven observed-modality subsets (Avg7). \ours\ attains the highest Avg7 on both non-zero binary accuracy (Acc-2) and weighted F1, ahead of strong recent baselines such as MoMKE, CMAD, and MMVM-VAE. Per-subset results and the full experimental setup are in Appendix~\ref{app:mosei}.}

\begin{table}[t]
\centering
\ifreview\color{revcolor}\fi
\captionsetup{position=top,skip=6pt}%
\caption{Non-clinical generalization on CMU-MOSEI, averaged over the seven observed-modality subsets (Avg7) and five seeds. Best in \textbf{bold}, second best \underline{underlined}.}
\label{tab:mosei_main}
\begin{adjustbox}{max width=0.55\linewidth}
\begin{tabular}{lcc}
\toprule
\textbf{Method} & Avg7 Acc-2 {\small($\uparrow$)} & Avg7 F1 {\small($\uparrow$)} \\
\midrule
COMPLETER & \res{74.3}{0.9} & \res{73.7}{0.8} \\
DiCMoR & \res{77.0}{0.4} & \res{76.1}{1.4} \\
IMDer & \res{75.8}{0.9} & \res{75.2}{0.7} \\
MoMKE & \res{\underline{78.2}}{0.3} & \res{\underline{77.6}}{0.3} \\
MMVM-VAE & \res{78.1}{0.2} & \res{76.9}{0.3} \\
SimMLM & \res{78.0}{0.3} & \res{\underline{77.6}}{0.8} \\
CMAD & \res{\underline{78.2}}{0.4} & \res{77.5}{0.6} \\
\rowcolor{gray!15}
\textbf{\ours} (Ours) & \res{\textbf{78.7}}{0.3} & \res{\textbf{78.1}}{0.5} \\
\bottomrule
\end{tabular}
\end{adjustbox}
\end{table}
\vspace{-0.5em}

\section{Conclusion}

We presented \ours, a missing-modality learning framework that combines adaptive cross-modal masking, embedding-level prediction, and context-conditional distribution alignment to mitigate representation collapse without raw-input reconstruction. \del{Across three MIMIC clinical tasks, }\ours\ \del{outperforms}\rev{achieves comparable or better performance than} strong missing-modality baselines \del{under both controlled MCAR evaluation and naturally occurring MNAR-like modality absence} \rev{on three MIMIC clinical tasks and on the CMU-MOSEI sentiment benchmark}. At the same time, \ours\ optimizes task-relevant latent prediction rather than faithful recovery of missing inputs, and is therefore unsuitable when human-interpretable reconstruction is required. \del{Our natural missingness evaluation does not identify the clinical mechanisms behind modality absence, such as acquisition decisions, workflow, or record linkage. Validation is centered on MIMIC clinical data, so broader testing on non-clinical multimodal benchmarks remains future work.} \rev{Broader external cohorts and additional domains remain promising directions for future work.}

\rev{\section*{Acknowledgments}
This work was supported by Institute of Information \& communications Technology Planning \& Evaluation (IITP) grant funded by the Korea government (MSIT) (No.~RS-2019-II190075, Artificial Intelligence Graduate School Program (KAIST), No.~RS-2022-II220713, Meta-learning Applicable to Real-world Problems, and No.~RS-2022-II220184, Development and Study of AI Technologies to Inexpensively Conform to Evolving Policy on Ethics).}

\clearpage
\bibliographystyle{unsrtnat}
\bibliography{ref}  

\appendix
\onecolumn
\onecolumn
\section{Theoretical Analysis and Proofs}
\label{app:proofs}

Here, we prove \textbf{Proposition~\ref{prop:stability}}, ensuring that our loss function is bounded and provides stable gradients, preventing the explosion issues common in distribution matching.

\begin{proposition}[Gradient Boundedness]
\label{prop:stability_restate}
Let $\|\rva_\ell\|_2 = 1$ be unit projection directions. The gradient of $\mathcal{L}\mth_{\text{CF}}$ with respect to the prediction $\widehat{\rvh}$ is bounded in terms of the sampled frequencies. Specifically, $\|\nabla_{\widehat{\rvh}} \mathcal{L}\mth_{\text{CF}}\|_2 \le 4\max\limits_k |\tau_k|$. 
\end{proposition}

\begin{proof}
The proof consists of two parts: the boundedness of the loss value and \del{the boundedness} of its gradient.

\textbf{1. Boundedness of Loss.}
Both the predicted and target characteristic functions are kernel-weighted averages of complex exponentials on the unit circle. For the target CF over observed samples $B_m$:
\[
|\varphi\mth_{\rvc_i}| = \left| \sum_{j \in B_m} w\mth_{ij} e^{\mathrm{i} \tau \rva^\top \rvh\mth_j} \right| \le \sum_{j \in B_m} w\mth_{ij} |e^{\mathrm{i} \theta}| = 1.
\]
Similarly, for the predicted CF over missing samples $B_m^c := \gB \setminus B_m$:
\[
|\widehat{\varphi}\mth_{\rvc_i}| = \left| \sum_{i' \in B_m^c} \widehat{w}\mth_{ii'} e^{\mathrm{i} \tau \rva^\top \widehat{\rvh}\mth_{i'}} \right| \le \sum_{i' \in B_m^c} \widehat{w}\mth_{ii'} = 1,
\]
where $\widehat{w}\mth_{ii'} = \kappa(\rvc_i, \rvc_{i'}) / \sum_{i''} \kappa(\rvc_i, \rvc_{i''})$ are the self-similarity weights among missing samples.
By the triangle inequality, the maximum distance is $|\widehat{\varphi}\mth_{\rvc_i} - \varphi\mth_{\rvc_i}| \le 2$.
Therefore, the squared loss is universally bounded: $\mathcal{L}\mth_{\text{CF}} \le 4$.

\textbf{2. Gradient Control via Stop-Gradient.}
Let $\xi_i := \rva^\top \widehat{\rvh}\mth_i$ and $\Delta := \widehat{\varphi}\mth_{\rvc_i} - \varphi\mth_{\rvc_i}$. The gradient of the predicted CF has two potential pathways:
\[
\frac{\partial \widehat{\varphi}\mth_{\rvc_i}}{\partial \widehat{\rvh}\mth_i}
= \sum_{i'} \underbrace{\frac{\partial \widehat{w}\mth_{ii'}}{\partial \widehat{\rvh}\mth_i}}_{\text{kernel path}} e^{\mathrm{i}\tau \xi_{i'}}
+ \sum_{i'} \widehat{w}\mth_{ii'} \cdot \mathrm{i}\tau \rva \cdot \mathbf{1}[i'=i] \cdot e^{\mathrm{i}\tau \xi_{i'}}.
\]
\del{We apply stop-gradient to the kernel weights, i.e., $w\mth_{ij} \leftarrow \mathsf{stopgrad}(w\mth_{ij})$. This eliminates the first term since the weights depend on context $\rvc$, and allowing gradients through this path would enable the model to manipulate context representations to trivially minimize the loss.}\rev{The first term vanishes because the weights depend on $\widehat{\rvh}\mth_i$ only through the contexts $\rvc$, which are computed from observed embeddings. We additionally apply stop-gradient to the kernel weights, i.e., $w\mth_{ij} \leftarrow \mathsf{stopgrad}(w\mth_{ij})$ and $\widehat{w}\mth_{ii'} \leftarrow \mathsf{stopgrad}(\widehat{w}\mth_{ii'})$, so that gradients do not flow into the contexts, which would otherwise let the model manipulate context representations to trivially minimize the loss.} With stop-gradient:
\begin{align*}
\frac{\partial \widehat{\varphi}\mth_{\rvc_i}}{\partial \widehat{\rvh}\mth_i}
&= \sum_{i'} \underbrace{\frac{\partial \widehat{w}\mth_{ii'}}{\partial \widehat{\rvh}\mth_i}}_{=\,0\;\text{(stop-grad)}} e^{\mathrm{i}\tau \xi_{i'}}
+ \sum_{i'} \widehat{w}\mth_{ii'} \cdot \mathrm{i}\tau \rva \cdot \underbrace{\mathbf{1}[i'=i]}_{=\,1\;\text{only if } i'=i} \cdot e^{\mathrm{i}\tau \xi_{i'}} \\
&= \widehat{w}\mth_{ii} \cdot \mathrm{i} \tau \rva \cdot \exp(\mathrm{i} \tau \xi_i),
\end{align*}
where $\widehat{w}\mth_{ii} \le 1$ is the self-weight of sample $i$.
Taking the norm of the total gradient:
\begin{align*}
\|\nabla_{\widehat{\rvh}\mth_i} |\Delta|^2\|_2 &= \| 2 \Re (\overline{\Delta} \cdot \widehat{w}\mth_{ii} \cdot \mathrm{i} \tau \rva \cdot e^{\mathrm{i}\tau \xi_i}) \|_2 \\
&\le 2 \cdot \underbrace{|\Delta|}_{\le 2} \cdot \underbrace{\widehat{w}\mth_{ii}}_{\le 1} \cdot |\tau| \cdot \underbrace{\|\rva\|_2}_{1} \cdot \underbrace{|e^{\mathrm{i}\tau \xi_i}|}_{1} \\
&\le 4 |\tau| \le 4\max\limits_k |\tau_k|.
\end{align*}
The kernel weighting introduces an additional factor $\widehat{w}\mth_{ii} \le 1$, which can only \emph{reduce} the gradient magnitude compared to the point-mass case. The gradient norm is linear in the largest sampled frequency $\max\limits_k |\tau_k|$ and independent of the context distribution or kernel bandwidth, \del{ensuring stable optimization with a smooth loss landscape.} \rev{so the gradient cannot explode during optimization.}

\rev{The argument above bounds the gradient of a single query's residual $|\Delta_i|^2$ with respect to its \emph{own} prediction $\widehat{\rvh}\mth_i$, through the self-weight $\widehat{w}\mth_{ii}$. For the batch-averaged loss
\[
\mathcal{L}\mth_{\text{CF}} = \frac{1}{|B_m^c|}\sum_{q\in B_m^c}\frac{1}{N_a N_\tau}\sum_{\ell,k}\big|\Delta_q(\tau_k,\rva_\ell)\big|^2,
\qquad \Delta_q := \widehat{\varphi}\mth_{\rvc_q} - \varphi\mth_{\rvc_q},
\]
however, each prediction $\widehat{\rvh}\mth_i$ also enters the predicted-side estimator of every other query $q$, since $\widehat{\varphi}\mth_{\rvc_q}=\sum_{i'\in B_m^c} \widehat{w}\mth_{qi'}\,e^{\mathrm{i}\tau\rva^\top\widehat{\rvh}\mth_{i'}}$ contains the term $i'=i$ with weight $\widehat{w}\mth_{qi}$. By the same unit-circle argument as in Part~2, the gradient of query $q$'s residual with respect to $\widehat{\rvh}\mth_i$ is bounded by $4\max_k|\tau_k|\,\widehat{w}\mth_{qi}$. Summing these cross-query contributions and averaging over the $|B_m^c|$ queries gives the per-prediction bound
\[
\big\|\nabla_{\widehat{\rvh}\mth_i}\mathcal{L}\mth_{\text{CF}}\big\|_2 \;\le\; \frac{4\max_k|\tau_k|}{|B_m^c|}\,C_i,
\qquad C_i := \sum_{q\in B_m^c} \widehat{w}\mth_{qi}.
\]
Because the weights are normalized over the predicted side, $\sum_{i\in B_m^c} \widehat{w}\mth_{qi}=1$ for each $q$, and hence $\sum_{i\in B_m^c} C_i = \sum_{q\in B_m^c}\sum_{i\in B_m^c} \widehat{w}\mth_{qi} = |B_m^c|$. Summing the per-prediction bound over all predictions therefore yields
\[
\sum_{i\in B_m^c}\big\|\nabla_{\widehat{\rvh}\mth_i}\mathcal{L}\mth_{\text{CF}}\big\|_2 \;\le\; \frac{4\max_k|\tau_k|}{|B_m^c|}\sum_{i\in B_m^c} C_i \;=\; 4\max_k|\tau_k|.
\]
Accounting for the cross-query contributions thus does not enlarge the bound: the total gradient over all predictions in $\mathcal{L}\mth_{\text{CF}}$ remains controlled by the same constant $4\max_k|\tau_k|$.}
\end{proof}

\section{Training Pipeline}

\begin{algorithm}[t]
\caption{\ours~Training}
\label{alg:selfmask}
\begin{algorithmic}[1]
\REQUIRE Dataset $\mathcal{D}$, encoders $\{\mathcal{E}\mth\}$, predictor $g_\phi$, mask head $h_\omega$, fusion $f_\psi$
\REQUIRE Loss weights $\alpha, \beta, \gamma$; EMA decay $\lambda$

\STATE Initialize $\bar{\phi} \leftarrow \phi$ \hfill\COMMENT{EMA predictor}

\FOR{each batch $(\mathbf{X}, y)$}
    \STATE Sample missing set $\miss$; observed set $\obs \leftarrow [M] \setminus \miss$
    \STATE $\rmZ\mth \leftarrow \mathcal{E}\mth(\rmX\mth)$ for $m \in \obs$
    \STATE \textcolor{gray}{\textit{// Cross-modal Masking (Section~\ref{sec:architecture})}}
    \STATE $\rmM\mth \leftarrow \texttt{TopK}\bigl(h_\omega([g_{\bar{\phi}}(\rmZ^{\obs}, \rmU^{\miss})]\mth), K\mth\bigr)$ for $m \in \obs$ \hfill\COMMENT{Eq.~(\ref{eq:adaptive_mask})}
    \STATE $\tilde{\rmZ}\mth \leftarrow \mathcal{E}\mth(\rmX\mth \odot (1-\rmM\mth) + \rmV\mth \odot \rmM\mth)$ \hfill\COMMENT{Eq.~(\ref{eq:enc_masked_obs})}
    \STATE $\rmM^{\prime\scaleto{(m)}{5.5pt}}, \tilde{\rmZ}^{\prime\scaleto{(m)}{5.5pt}}$: same as above with $K^{\prime\scaleto{(m)}{5.5pt}}$
    \STATE \textcolor{gray}{\textit{// Cross-modal Prediction (Section~\ref{sec:predicting_missing})}}
    \STATE $\widehat{\rmZ} \leftarrow g_\phi(\tilde{\rmZ}^{\obs}, \rmU^{\miss})$ \hfill\COMMENT{Eq.~(\ref{eq:enc_recon})}
    \STATE $\mathcal{L}_{\text{obs}} \leftarrow \|(\widehat{\rmZ}\mth - \rmZ\mth) \odot \rmM\mth\|_F^2$ for $m \in \obs$ \hfill\COMMENT{Eq.~(\ref{eq:obs_loss})}
    \STATE \textcolor{gray}{\textit{// Cross-modal Consistency (Section~\ref{sec:architecture})}}
    \STATE $\doublehat{\rmZ} \leftarrow g_\phi(\{\tilde{\rmZ}^{\prime\scaleto{(m)}{5.5pt}}\}_{m \in \obs}, \widehat{\rmZ}^{\miss})$ \hfill\COMMENT{Eq.~(\ref{eq:cross_modal_pred})}
    \STATE $\mathcal{L}_{\text{cross}} \leftarrow \|(\doublehat{\rmZ}\mth - \rmZ\mth) \odot \rmM^{\prime\scaleto{(m)}{5.5pt}}\|_F^2$ for $m \in \obs$ \hfill\COMMENT{Eq.~(\ref{eq:cross_loss})}
    \STATE \textcolor{gray}{\textit{// CF Alignment \& Task (Section~\ref{sec:context_cf})}}
    \STATE $\mathcal{L}_{\text{CF}} \leftarrow$ CF matching loss \hfill\COMMENT{Eq.~(\ref{eq:cf_matching_loss})}
    \STATE $\hat{y} \leftarrow f_\psi(\rvh^{\obs}, \widehat{\rvh}^{\miss})$; ~$\mathcal{L}_{\text{task}} \leftarrow \text{Loss}(\hat{y}, y)$
    \STATE \textcolor{gray}{\textit{// Update}}
    \STATE $\mathcal{L} \leftarrow \mathcal{L}_{\text{task}} + \alpha \mathcal{L}_{\text{obs}} + \beta \mathcal{L}_{\text{cross}} + \gamma \mathcal{L}_{\text{CF}}$ \hfill\COMMENT{Eq.~(\ref{eq:total_loss})}
    \STATE Update $\phi, \psi, \omega$; ~~$\bar{\phi} \leftarrow \lambda \bar{\phi} + (1-\lambda) \phi$
\ENDFOR
\end{algorithmic}
\end{algorithm}

Algorithm~\ref{alg:selfmask} summarizes the training procedure. Each phase corresponds to the method sections: adaptive masking generates context-aware masks via EMA predictor, cross-modal prediction reconstructs both masked observed and missing modalities, and CF alignment regularizes the predicted representations to match the conditional distribution of observed ones.

\section{Related Work}
\label{app:related_work}

\subsection{Modeling under Missing Modalities}
\del{Missing modalities remain a key challenge in deploying multimodal systems across clinical, affective, and perceptual tasks \citep{yao2024drfuse, zhang2022m3care, wang2023incomplete, xu2024leveraging, ma2021smil, wang2023multi}. Early work used variational or adversarial generators to recover missing views \citep{dorent2019hetero, sharma2019missing}, but pixel- or token-level synthesis is noisy and computationally heavy \citep{yao2024drfuse}. Recent methods instead reason in latent space through diverse strategies. Disentanglement-based approaches decompose representations into shared and modality-specific factors \citep{wang2023multi, yao2024drfuse, robinet2024drim}. Knowledge distillation methods transfer knowledge from complete to incomplete modality settings via Bayesian meta-learning or cross-modal attention alignment \citep{ma2021smil, zhuang2025cmad}. Graph-based methods model inter-modality relations explicitly through modality-adaptive graphs or contrastive losses \citep{zhang2022m3care, wu2024multimodal}. Generative approaches learn flexible missing distributions using conditional normalizing flows \citep{wang2023distribution}. Mixture-of-experts approaches dynamically combine unimodal predictors with soft routing and modality gating \citep{xu2024leveraging, han2024fusemoe, li2025simmlm}. \rev{Across these approaches, the supervision for recovery is tied to the missing feature paired with the same sample. \ours\ departs from this in two ways: its alignment target is the conditional distribution of representations observed in contextually similar samples rather than the sample-paired missing feature, and its masking is learned rather than random.}}
\rev{Missing modalities remain a key challenge in deploying multimodal systems across clinical, affective, and perceptual tasks \citep{yao2024drfuse, zhang2022m3care, wang2023incomplete, xu2024leveraging, ma2021smil, wang2023multi}. Even multimodal Transformers are sensitive to missing modalities, and the best fusion strategy depends on the dataset \citep{ma2022multimodal}. Early work used variational or adversarial generators to recover missing views \citep{dorent2019hetero, sharma2019missing}, but accurately synthesizing one modality from another, such as medical images from EHR data, can be infeasible \citep{yao2024drfuse}. Recent methods instead reason in latent space through diverse strategies. Disentanglement-based approaches decompose representations into shared and modality-specific factors \citep{wang2023multi, yao2024drfuse, robinet2024drim}. Meta-learning and distillation methods transfer knowledge from complete-modality data, via Bayesian meta-learned feature reconstruction \citep{ma2021smil} or correlation-aware teacher--student distillation \citep{zhuang2025cmad}. Graph-based methods propagate information over patient-similarity graphs \citep{zhang2022m3care} or patient--modality bipartite graphs with contrastive objectives \citep{wu2024multimodal}. Generative approaches recover missing modalities with class-conditional normalizing flows \citep{wang2023distribution} or score-based diffusion \citep{wang2023incomplete} so that recovered data follow the original distribution. Mixture-of-experts approaches dynamically combine modality-specific experts or representations through learned routing and gating \citep{xu2024leveraging, han2024fusemoe, yun2024flexmoe, li2025simmlm}. Beyond multimodal learning, missing-value imputation has also been cast as distribution matching between batches mapped to a latent space with invertible networks \citep{zhao2023transformed}. Predicting missing representations from observed ones is itself common, through dual prediction \citep{lin2021completer}, normalizing flows \citep{wang2023distribution}, or diffusion \citep{wang2023incomplete}, and these methods derive their recovery or generative supervision from complete samples in which the missing modality is observed. M3Care instead imputes a point estimate aggregated from similar patients \citep{zhang2022m3care}. \ours\ differs in its training target, which is the distribution of representations observed in similar contexts.}

\subsection{Representation Learning for Multimodal Robustness}
\del{Self-supervised learning (SSL) leverages unlabeled data to capture modality-agnostic structure, complementing supervised adaptation. Contrastive objectives align partial and complete views of the same instance to prevent modality collapse \citep{wu2024multimodal, lin2023missmodal}, while other works design augmentations that keep embeddings stable under structured dropout \citep{nguyen2025robult}. Masked autoencoding treats missing modalities as extreme masks: impuTMAE \citep{boyko2025imputmae} extends ViT-MAE to heterogeneous medical inputs, and analyses show masking noise emphasizes perceptually informative subspaces \citep{balestriero2024learning}. Joint-Embedding Predictive Architectures (JEPA) instead predict latent codes of missing views from available ones, avoiding contrastive negatives and remaining effective with partial observations \citep{lei2025m3jepa}.}
\rev{Self-supervised learning (SSL) leverages unlabeled data to capture modality-agnostic structure, complementing supervised adaptation. Contrastive and distribution-distance objectives align the representations of modality-missing and modality-complete data \citep{lin2023missmodal} or enforce mutual consistency to prevent modality collapse \citep{wu2024multimodal}, while Robult combines a soft positive-unlabeled contrastive loss with latent reconstruction to retain redundant and modality-specific information \citep{nguyen2025robult}. Masked autoencoding treats missing modalities as extreme masks: MultiMAE masks tokens across input modalities for cross-modal predictive coding \citep{bachmann2022multimae}, and impuTMAE extends ViT-MAE to heterogeneous, incomplete medical inputs \citep{boyko2025imputmae}. Balestriero and LeCun show, however, that reconstruction biases features toward high-variance but perceptually uninformative subspaces, which masking only partly mitigates \citep{balestriero2024learning}. Latent-prediction methods instead predict representations rather than inputs: data2vec predicts latent targets of the full input from a masked view using an EMA teacher \citep{baevski2022data2vec}, I-JEPA predicts target-block embeddings from a context block \citep{assran2023self}, and M3-JEPA predicts the embedding of one modality from another to align them \citep{lei2025m3jepa}. Such joint-embedding objectives risk complete or dimensional collapse, the latter occurring even in contrastive learning \citep{jing2022understanding}, and SIGReg counters this by constraining embeddings toward an isotropic Gaussian \citep{balestriero2025}. Informed (non-random) masking has also been studied in SSL, with a masking function learned adversarially \citep{shi2022adversarial} or masks guided by the attention of an EMA teacher \citep{kakogeorgiou2022hide}.}
\section{Additional Experimental Results}
\label{app:additional_analyses}

\subsection{Representation Diagnostics and Qualitative Analysis}
\label{app:repr_diagnostics}

Downstream performance alone does not prove that predicted missing representations preserve meaningful structure. We therefore measure collapse-related diagnostics on MIMIC complete-case test samples by masking one modality and comparing predicted representations with the corresponding real representations.

\begin{table}[ht]
\centering
\captionsetup{position=top,skip=6pt}
\caption{Representation diagnostics on MIMIC mortality under one-modality-missing evaluation. Higher variance and diversity indicate less collapse.}
\label{tab:app_repr_diagnostics}
\begin{adjustbox}{max width=0.56\linewidth}
\begin{tabular}{lcc}
\toprule
\textbf{Configuration} & Repr. Variance {\small($\uparrow$)} & Diversity {\small($\uparrow$)} \\
\midrule
No $\mathcal{L}_{CF}$ & 0.466 & 0.488 \\
\rowcolor{gray!15}
With $\mathcal{L}_{CF}$ & \textbf{0.540} & \textbf{0.568} \\
\bottomrule
\end{tabular}
\end{adjustbox}
\end{table}

\begin{figure}[!h]
\centering
\includegraphics[width=0.75\linewidth]{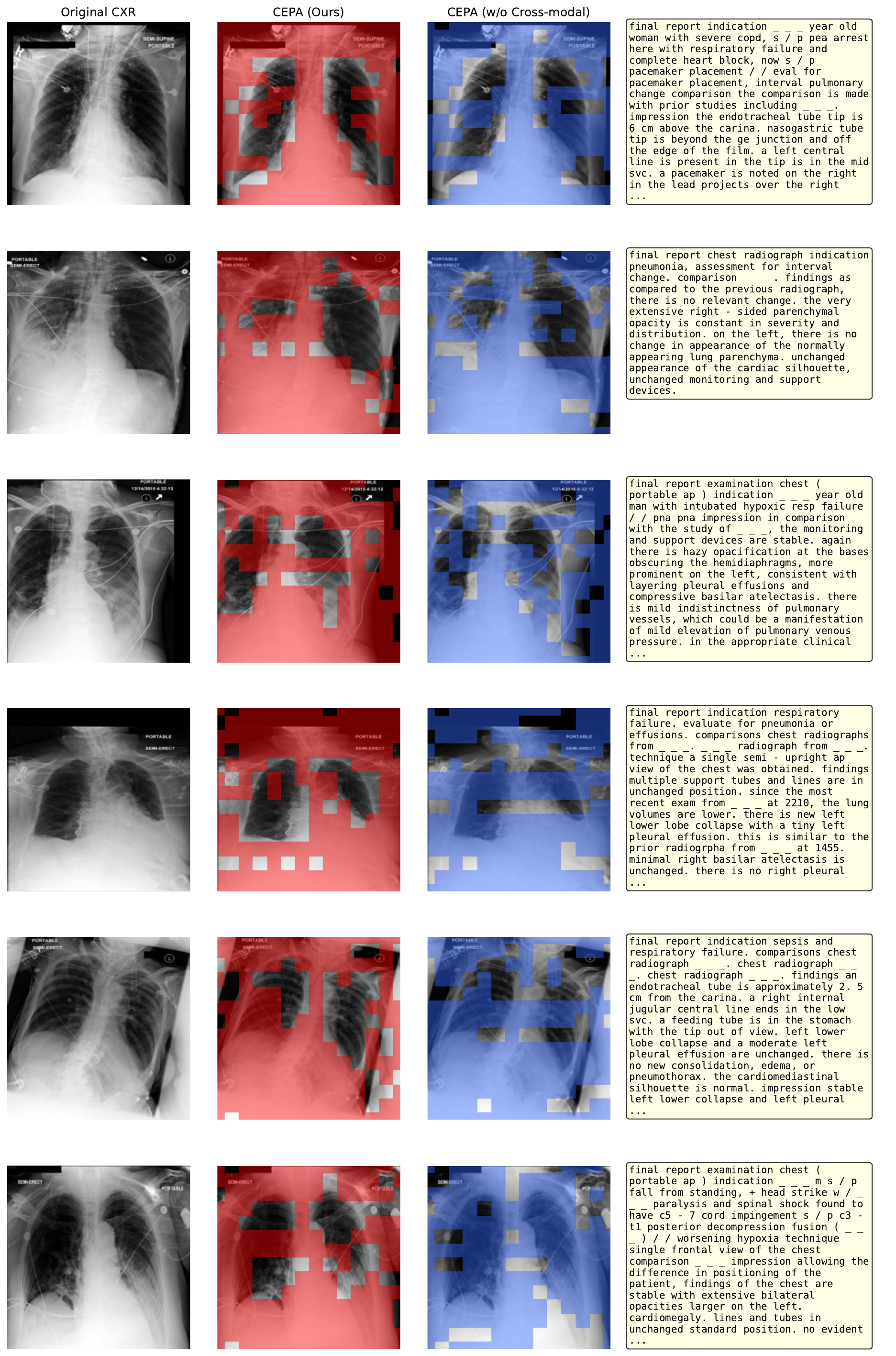}
\caption{Qualitative mask predictions on MIMIC mortality test cases. Each row shows the original CXR (left), CEPA's predicted mask (center, red overlay), the predicted mask without cross-modal conditioning on TXT (right, blue overlay), and the paired radiology report (far right). Cross-modal conditioning preserves clinically salient thoracic regions while masking peripheral areas, whereas removing cross-modal context shifts the mask pattern to less informative regions.}
\label{fig:mask_qualitative}
\vspace{-2em}
\end{figure}

\begin{figure}[ht]
\centering
\includegraphics[width=0.4\linewidth]{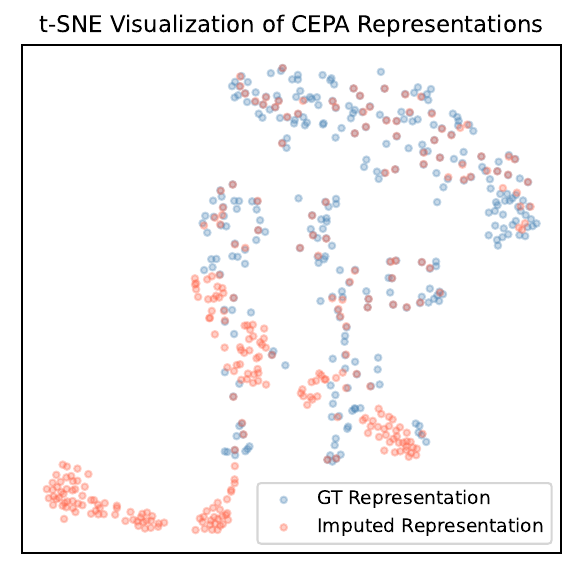}
\caption{t-SNE visualization of pooled fused representations on the MIMIC mortality test set. Ground-truth representations (blue) and \ours-imputed representations (red).}
\label{fig:tsne_imputed_vs_gt}
\end{figure}

\textbf{Qualitative diagnostics.} \del{We additionally inspect \del{latent-space visualizations and cross-modal masking maps}\rev{cross-modal masking maps and latent-space visualizations}. \rev{Cross-modal mask visualizations (Figure~\ref{fig:mask_qualitative}) show that predicted CXR masks change when TXT context is available, preserving clinically salient thoracic regions while masking less informative areas.} Figure~\ref{fig:tsne_imputed_vs_gt} shows that imputed fused representations align with the corresponding real representations rather than collapsing to a single fallback region. \del{Cross-modal mask visualizations (Figure~\ref{fig:mask_qualitative}) show that predicted CXR masks change when TXT context is available, preserving clinically salient thoracic regions while masking less informative areas.} These qualitative results support the quantitative diagnostics: \ours\ learns context-dependent latent completion\del{ rather than}\rev{, not} a static \del{replacement} token.}\rev{We also visualize the learned masks and the imputed representations. Predicted CXR masks change when TXT context is available (Figure~\ref{fig:mask_qualitative}), and imputed fused representations align with their real counterparts rather than collapsing to a single fallback region (Figure~\ref{fig:tsne_imputed_vs_gt}). Together with Table~\ref{tab:app_repr_diagnostics}, this indicates context-dependent latent completion rather than a static token.}

\subsection{Computational Cost}
\label{app:computational_cost}

\del{Finally, we}\rev{We} compare inference-time cost under the same encoder backbone. Masking, reconstruction, and CF alignment are training-time objectives and are inactive at inference.

\begin{table}[ht]
\centering
\captionsetup{position=top,skip=6pt}
\caption{Computational cost on MIMIC mortality using NVIDIA RTX PRO 6000, batch size 16, and three measured inference passes after warmup.}
\label{tab:app_cost}
\begin{adjustbox}{max width=0.62\linewidth}
\begin{tabular}{lcc}
\toprule
\textbf{Method} & Params (M) & Infer (samples/s) {\small($\uparrow$)} \\
\midrule
SMIL & 205.8 & 173.2 \\
ShaSpec & 206.4 & 172.0 \\
\rowcolor{gray!15}
\textbf{\ours} & 213.8 & 171.9 \\
FuseMoE & 210.2 & 169.1 \\
Flex-MoE & 212.5 & 144.9 \\
DRIM & 417.3 & 78.7 \\
\bottomrule
\end{tabular}
\end{adjustbox}
\end{table}

\ours\ adds \del{3.6\% parameters over the lightest baselines}\rev{about 4\% parameters over SMIL and ShaSpec, the lightest baselines,} and has \del{inference throughput comparable to SMIL and ShaSpec}\rev{comparable inference throughput}. The main overhead is training-time only, where the additional prediction and alignment objectives increase wall-clock time by approximately 1.8$\times$.

\subsection{Performance Bounds and Available-Only Baseline}
\label{app:performance_bounds}

We add explicit empirical anchors for the missing-modality setting. The complete-data model provides an approximate upper bound, while static replacement and available-only prediction provide simple lower-cost alternatives. This comparison tests whether latent completion contributes predictive value beyond simply aggregating the observed modalities.

\begin{table}[ht]
\centering
\captionsetup{position=top,skip=6pt}
\caption{Performance bounds on MIMIC mortality at 50\% missing modality ratio. AUROC is reported as mean$\pm$std. Recovery rate is computed relative to Zero Fill and Complete Data.}
\label{tab:app_performance_bounds}
\begin{adjustbox}{max width=0.70\linewidth}
\begin{tabular}{lcc}
\toprule
\textbf{Method} & AUROC {\small($\uparrow$)} & Recovery Rate {\small($\uparrow$)} \\
\midrule
Complete Data (0\% missing ceiling) & 86.7 & 100.0\% \\
Zero Fill & 77.5 \PM 0.8 & 0.0\% \\
Available-Only & 78.2 \PM 0.7 & 7.6\% \\
DRIM & \rev{78.7 \PM 1.6} & \rev{13.0\%} \\
FuseMoE & \rev{78.6 \PM 0.6} & \rev{12.0\%} \\
Flex-MoE & 79.6 \PM 1.2 & 22.8\% \\
\rev{MMVM-VAE} & \rev{79.8 \PM 0.3} & \rev{25.0\%} \\
\rowcolor{gray!15}
\textbf{\ours} & \textbf{81.1 \PM 0.6} & \textbf{39.1\%} \\
\bottomrule
\end{tabular}
\end{adjustbox}
\end{table}

\ours\ outperforms Available-Only by 2.9 AUROC, indicating that the predicted latent representations provide task-useful information beyond directly using the observed modalities alone. The result also separates \ours\ from zero-cost static replacement strategies.

\rev{\subsection{Paired Significance Tests and Confidence Intervals}
\label{app:significance}

To assess whether the mean improvements in Table~\ref{tab:main} are statistically reliable, we run seed-paired tests at $50\%$ missingness. For each metric we compare \ours\ against the baseline with the strongest mean performance on that metric, using matched seeds, and report the paired $p$-value together with the $95\%$ confidence interval of the per-seed difference\rev{ (Table~\ref{tab:app_significance})}.}

\begin{table}[ht]
\centering
\captionsetup{position=top,skip=6pt}
\ifreview\color{revcolor}\fi
\caption{\ours\ versus the strongest baseline per metric at $50\%$ missingness. Phenotyping AUROC lists both baselines that tie for strongest. $\Delta$ is the per-seed difference (\ours\ minus baseline) and the interval is its $95\%$ confidence interval.}
\label{tab:app_significance}
\begin{adjustbox}{max width=\linewidth}
\begin{tabular}{llcccc}
\toprule
\textbf{Task} & \textbf{Metric} & \textbf{\ours} & \textbf{Strongest baseline} & \textbf{Paired $p$} & \textbf{$\Delta$ 95\% CI} \\
\midrule
In-hospital mortality & AUROC & 81.1 \PM 0.6 & MMVM-VAE 79.8 \PM 0.3 & 0.018 & $[+0.37, +2.23]$ \\
 & AUPRC & 50.6 \PM 2.0 & Flex-MoE 48.5 \PM 2.8 & 0.003 & $[+1.17, +3.03]$ \\
Phenotyping & AUROC & 70.8 \PM 0.3 & SMIL 70.5 \PM 0.4 & 0.009 & $[+0.12, +0.48]$ \\
 & AUROC & 70.8 \PM 0.3 & FuseMoE 70.5 \PM 0.4 & 0.023 & $[+0.07, +0.53]$ \\
 & AUPRC & 42.8 \PM 0.4 & FuseMoE 42.5 \PM 0.3 & 0.013 & $[+0.10, +0.50]$ \\
Length-of-stay & MAE & 72.9 \PM 0.7 & M3Care 74.8 \PM 1.3 & 0.002 & $[-2.65, -1.15]$ \\
 & $\kappa\times100$ & 30.2 \PM 3.6 & FuseMoE 27.7 \PM 0.5 & 0.150 & $[-1.37, +6.37]$ \\
\bottomrule
\end{tabular}
\end{adjustbox}
\end{table}

\rev{For every metric except length-of-stay $\kappa$, the paired difference favors \ours\ and the $95\%$ confidence interval lies entirely on the favorable side of zero. On length-of-stay $\kappa$ the interval includes zero, so we do not claim a significant improvement on that metric.}

\rev{\subsection{Non-clinical Evaluation on CMU-MOSEI}
\label{app:mosei}

We evaluate on CMU-MOSEI, an audio--language--vision sentiment benchmark, as a non-clinical test of generalization. The processed set contains $3{,}225$ videos and $22{,}856$ utterances, split into $2{,}249/300/676$ train/validation/test videos. We follow the standard pre-extracted-feature setting: $512$-dimensional Wav2Vec acoustic (A), $1{,}024$-dimensional DeBERTa language (L), and $1{,}024$-dimensional MANet visual (V) features, with upstream encoders not fine-tuned. Each utterance feature is projected to $256$ dimensions, and each video is a variable-length sequence of utterance tokens encoded by a lightweight modality-specific temporal Transformer. All compared methods share the same feature cache, projection and temporal-encoding interface, encoder initialization, data split, and missing-pattern assignments; their method-specific recovery and fusion modules operate on the resulting representations.

During training we remove one modality with probability $2/3$ and two modalities with probability $1/3$ at the video level. We train each method five times with seeds $0$--$4$, select the checkpoint with the lowest validation MAE, and test on all seven observed-modality configurations (ALV, AL, AV, LV, A, L, V). Avg7 denotes the average over these seven configurations. Following the standard protocol we report non-zero-label binary accuracy (Acc-2) and weighted F1. Baselines span several \del{missing-modality} paradigms: expert-based learning (MoMKE~\citep{xu2024leveraging}, SimMLM~\citep{li2025simmlm}), distribution-consistent flow recovery (DiCMoR~\citep{wang2023distribution}), diffusion-based recovery (IMDer~\citep{wang2023incomplete}), teacher--student distillation (CMAD~\citep{zhuang2025cmad}), variational generative recovery (MMVM-VAE~\citep{sutter2024unity}), and contrastive multi-view completion (COMPLETER~\citep{lin2021completer}).}

\begin{table}[ht]
\centering
\captionsetup{position=top,skip=6pt}
\ifreview\color{revcolor}\fi
\footnotesize
\caption{Per-subset \textbf{non-zero binary accuracy (Acc-2)} on CMU-MOSEI over five seeds (mean${\pm}$std). A: audio, L: language, V: vision. Avg7 averages the seven subsets. Per-column best in \textbf{bold}.}
\label{tab:app_mosei_acc}
\begin{adjustbox}{max width=\linewidth}
\begin{tabular}{l cccccccc}
\toprule
\textbf{Method} & \textbf{ALV} & \textbf{AL} & \textbf{AV} & \textbf{LV} & \textbf{A} & \textbf{L} & \textbf{V} & \textbf{Avg7} \\
\midrule
COMPLETER (CVPR'21) & 80.1{\tiny$\pm$0.9} & 80.8{\tiny$\pm$0.2} & 66.2{\tiny$\pm$2.3} & 80.4{\tiny$\pm$0.4} & 66.4{\tiny$\pm$1.3} & 81.1{\tiny$\pm$0.2} & 64.7{\tiny$\pm$1.7} & 74.3{\tiny$\pm$0.9} \\
DiCMoR (ICCV'23) & 84.9{\tiny$\pm$0.5} & 85.0{\tiny$\pm$0.7} & 66.3{\tiny$\pm$1.1} & 84.8{\tiny$\pm$1.0} & 66.1{\tiny$\pm$2.0} & 84.7{\tiny$\pm$1.1} & 66.9{\tiny$\pm$1.2} & 77.0{\tiny$\pm$0.4} \\
IMDer (NeurIPS'23) & 84.4{\tiny$\pm$0.4} & 84.1{\tiny$\pm$0.6} & 65.9{\tiny$\pm$2.0} & 83.9{\tiny$\pm$1.0} & 64.3{\tiny$\pm$1.7} & 83.9{\tiny$\pm$1.3} & 64.0{\tiny$\pm$1.8} & 75.8{\tiny$\pm$0.9} \\
MoMKE (ACM MM'24) & 86.3{\tiny$\pm$0.2} & \textbf{86.3}{\tiny$\pm$0.1} & 68.7{\tiny$\pm$0.7} & 85.7{\tiny$\pm$0.2} & 67.7{\tiny$\pm$1.3} & 85.4{\tiny$\pm$0.2} & 66.9{\tiny$\pm$1.0} & 78.2{\tiny$\pm$0.3} \\
MMVM-VAE (NeurIPS'24) & 85.5{\tiny$\pm$0.3} & 85.7{\tiny$\pm$0.4} & 69.2{\tiny$\pm$0.4} & 85.5{\tiny$\pm$0.3} & 68.0{\tiny$\pm$0.1} & 85.4{\tiny$\pm$0.2} & \textbf{67.3}{\tiny$\pm$0.2} & 78.1{\tiny$\pm$0.2} \\
SimMLM (ICCV'25) & 85.7{\tiny$\pm$0.2} & 85.7{\tiny$\pm$0.3} & 69.4{\tiny$\pm$1.1} & 85.9{\tiny$\pm$0.2} & 68.5{\tiny$\pm$1.0} & 85.5{\tiny$\pm$0.4} & 65.6{\tiny$\pm$1.3} & 78.0{\tiny$\pm$0.3} \\
CMAD (ICCV'25) & 86.2{\tiny$\pm$0.2} & 86.2{\tiny$\pm$0.3} & 68.7{\tiny$\pm$1.1} & 86.1{\tiny$\pm$0.4} & 68.4{\tiny$\pm$0.8} & 85.9{\tiny$\pm$0.4} & 65.9{\tiny$\pm$1.4} & 78.2{\tiny$\pm$0.4} \\
\rowcolor{gray!15}
\textbf{\ours} (Ours) & \textbf{86.4}{\tiny$\pm$0.2} & \textbf{86.3}{\tiny$\pm$0.3} & \textbf{70.0}{\tiny$\pm$0.9} & \textbf{86.5}{\tiny$\pm$0.6} & \textbf{69.4}{\tiny$\pm$0.5} & \textbf{86.3}{\tiny$\pm$0.2} & 66.0{\tiny$\pm$0.7} & \textbf{78.7}{\tiny$\pm$0.3} \\
\bottomrule
\end{tabular}
\end{adjustbox}
\end{table}

\begin{table}[ht]
\centering
\captionsetup{position=top,skip=6pt}
\ifreview\color{revcolor}\fi
\footnotesize
\caption{Per-subset \textbf{weighted F1} on CMU-MOSEI over five seeds (mean${\pm}$std). Columns and conventions as in Table~\ref{tab:app_mosei_acc}.}
\label{tab:app_mosei_f1}
\begin{adjustbox}{max width=\linewidth}
\begin{tabular}{l cccccccc}
\toprule
\textbf{Method} & \textbf{ALV} & \textbf{AL} & \textbf{AV} & \textbf{LV} & \textbf{A} & \textbf{L} & \textbf{V} & \textbf{Avg7} \\
\midrule
COMPLETER (CVPR'21) & 80.1{\tiny$\pm$0.8} & 80.9{\tiny$\pm$0.2} & 65.8{\tiny$\pm$2.0} & 80.4{\tiny$\pm$0.4} & 64.1{\tiny$\pm$1.5} & 81.2{\tiny$\pm$0.2} & 63.7{\tiny$\pm$2.6} & 73.7{\tiny$\pm$0.8} \\
DiCMoR (ICCV'23) & 84.8{\tiny$\pm$0.3} & 84.9{\tiny$\pm$0.5} & 65.2{\tiny$\pm$1.7} & 84.8{\tiny$\pm$0.8} & 64.0{\tiny$\pm$2.2} & 84.6{\tiny$\pm$0.9} & 64.1{\tiny$\pm$2.6} & 76.1{\tiny$\pm$1.4} \\
IMDer (NeurIPS'23) & 84.2{\tiny$\pm$0.7} & 84.1{\tiny$\pm$0.5} & 64.7{\tiny$\pm$2.1} & 83.7{\tiny$\pm$0.6} & 63.2{\tiny$\pm$1.3} & 83.0{\tiny$\pm$1.2} & 63.2{\tiny$\pm$1.3} & 75.2{\tiny$\pm$0.7} \\
MoMKE (ACM MM'24) & 86.2{\tiny$\pm$0.2} & \textbf{86.2}{\tiny$\pm$0.1} & 67.4{\tiny$\pm$0.4} & 85.6{\tiny$\pm$0.3} & 67.4{\tiny$\pm$0.5} & 85.3{\tiny$\pm$0.3} & 65.0{\tiny$\pm$0.4} & 77.6{\tiny$\pm$0.3} \\
MMVM-VAE (NeurIPS'24) & 85.4{\tiny$\pm$0.3} & 85.6{\tiny$\pm$0.4} & 67.1{\tiny$\pm$0.7} & 85.4{\tiny$\pm$0.3} & 63.8{\tiny$\pm$0.2} & 85.4{\tiny$\pm$0.1} & \textbf{65.3}{\tiny$\pm$0.3} & 76.9{\tiny$\pm$0.3} \\
SimMLM (ICCV'25) & 85.5{\tiny$\pm$0.3} & 85.6{\tiny$\pm$0.3} & \textbf{68.3}{\tiny$\pm$2.3} & 85.8{\tiny$\pm$0.2} & \textbf{68.3}{\tiny$\pm$0.8} & 85.5{\tiny$\pm$0.3} & 64.6{\tiny$\pm$1.7} & 77.6{\tiny$\pm$0.8} \\
CMAD (ICCV'25) & 86.2{\tiny$\pm$0.2} & 86.1{\tiny$\pm$0.3} & 67.3{\tiny$\pm$1.3} & 86.1{\tiny$\pm$0.3} & 65.8{\tiny$\pm$1.3} & 85.9{\tiny$\pm$0.3} & 65.0{\tiny$\pm$2.6} & 77.5{\tiny$\pm$0.6} \\
\rowcolor{gray!15}
\textbf{\ours} (Ours) & \textbf{86.3}{\tiny$\pm$0.2} & \textbf{86.2}{\tiny$\pm$0.3} & 68.1{\tiny$\pm$1.4} & \textbf{86.2}{\tiny$\pm$0.6} & \textbf{68.3}{\tiny$\pm$0.9} & \textbf{86.2}{\tiny$\pm$0.2} & 65.1{\tiny$\pm$1.4} & \textbf{78.1}{\tiny$\pm$0.5} \\
\bottomrule
\end{tabular}
\end{adjustbox}
\end{table}

\rev{\ours\ obtains the highest Avg7 for both Acc-2 and weighted F1. It also attains the highest Acc-2 under AV and A, where the language modality is unavailable, so its advantage is not confined to configurations that retain the dominant language modality.}

\subsection{Evaluation on HAIM-MIMIC-MM}
\label{app:haim}

To complement our MedFuse-based benchmark, we additionally evaluate on HAIM-MIMIC-MM, a standardized multimodal MIMIC benchmark. HAIM and our main setup serve different purposes: HAIM provides a community-recognized construction for reproducibility, while our MedFuse-based cohort enables evaluation under naturally observed modality absence. We therefore use HAIM as an additional benchmark check rather than as external-domain evidence.

\begin{table}[ht]
\centering
\captionsetup{position=top,skip=6pt}
\caption{HAIM-MIMIC-MM mortality evaluation under missing modality stress tests. AUROC is reported as mean$\pm$std.}
\label{tab:app_haim}
\begin{adjustbox}{max width=0.62\linewidth}
\begin{tabular}{lcc}
\toprule
\textbf{Method} & 50\% Missing & 75\% Missing \\
\midrule
DRIM & 79.2 \PM 1.1 & 75.8 \PM 1.3 \\
FuseMoE & 78.5 \PM 0.9 & 74.1 \PM 1.5 \\
Flex-MoE & 79.3 \PM 1.2 & 76.5 \PM 1.4 \\
\rowcolor{gray!15}
\textbf{\ours} & \textbf{80.6 \PM 0.8} & \textbf{77.3 \PM 1.0} \\
\bottomrule
\end{tabular}
\end{adjustbox}
\end{table}

\subsection{Training Missingness Distribution Sensitivity}
\label{app:training_distribution}

The main controlled protocol uses a balanced missingness curriculum with equal proportions of complete, one-missing, and two-missing samples. To test whether the method is overly tuned to this curriculum, we compare against a skewed training distribution \del{where the most informative modality is more frequently removed}\rev{in which EHR is removed more often than under the balanced curriculum}. Both models \del{are evaluated under}\rev{use} the same controlled missing-ratio test protocol.

\begin{table}[ht]
\centering
\captionsetup{position=top,skip=6pt}
\caption{Training missingness distribution sensitivity on MIMIC mortality (AUROC, mean$\pm$std).}
\label{tab:app_training_distribution}
\begin{adjustbox}{max width=0.74\linewidth}
\begin{tabular}{lccc}
\toprule
\textbf{Training Distribution} & 50\% & 75\% & 90\% \\
\midrule
Balanced (1/3 each) & 81.1 \PM 0.6 & 78.0 \PM 1.1 & 76.5 \PM 1.3 \\
Skewed-EHR & 80.8 \PM 0.6 & 78.3 \PM 0.8 & 76.8 \PM 0.9 \\
\bottomrule
\end{tabular}
\end{adjustbox}
\end{table}

The performance difference is within 0.3 AUROC across the evaluated missing ratios, suggesting that the learned latent completion is not brittle to the exact balanced curriculum used in the main controlled experiments.

\subsection{Alignment Objective and Loss Ablations}
\label{app:alignment_ablation}

We compare the proposed context-conditional CF alignment against marginal MMD and against removing the distributional regularizer. The comparison isolates the value of context-conditioned distribution matching.

\begin{table}[ht]
\centering
\captionsetup{position=top,skip=6pt}
\caption{Regularization ablation on MIMIC mortality. AUROC is reported as mean$\pm$std.}
\label{tab:app_regularizer}
\begin{adjustbox}{max width=0.70\linewidth}
\begin{tabular}{lccc}
\toprule
\textbf{Regularizer} & 50\% & 75\% & 90\% \\
\midrule
$\mathcal{L}_{obs}+\mathcal{L}_{cross}$ only & 79.5 \PM 0.7 & 77.1 \PM 0.9 & 75.5 \PM 1.0 \\
MMD & 80.4 \PM 0.8 & 77.3 \PM 1.0 & 75.7 \PM 1.1 \\
\rowcolor{gray!15}
$\mathcal{L}_{CF}$ (Ours) & \textbf{81.1 \PM 0.6} & \textbf{78.0 \PM 1.1} & \textbf{76.5 \PM 1.3} \\
\bottomrule
\end{tabular}
\end{adjustbox}
\end{table}

The context-conditional CF term improves over both marginal MMD and no distributional alignment. \del{The extended loss ablation further shows}\rev{The loss ablation in Table~\ref{tab:loss_ablation} further shows} that $\mathcal{L}_{cross}+\mathcal{L}_{CF}$ remains strong even without $\mathcal{L}_{obs}$, while the full objective performs best. The same comparison in the synthetic setting is shown in Figure~\ref{fig:synthetic}(c)\del{ of the main text}, where CF (Ours) consistently outperforms MMD across $M\in\{1,2,4,8\}$ observed modalities.

\rev{\subsection{Conditional CF Estimator: Bandwidth and Support Reliability}
\label{app:cf_reliability}

We examine the reliability of the conditional CF estimator, addressing its sensitivity to the kernel bandwidth, the minibatch support \del{available to form}\rev{used by} the estimator, and the sampling variance of the CF target.

\textbf{Bandwidth sensitivity.} We vary the kernel bandwidth $\sigma$ and evaluate mortality at $50\%$ missingness over five seeds. In addition to fixed bandwidths, we evaluate the per-minibatch median rule, which pools the $\ell_2$-normalized query and reference contexts and sets $\sigma_m=\mathrm{median}\{\lVert\rvc_i-\rvc_j\rVert\}$. The fixed-bandwidth results vary by at most $0.8$ AUROC across the range $0.1$ to $2.0$, and the value $\sigma=1.0$ used for the main results is within $0.3$ AUROC of the best fixed setting (Table~\ref{tab:app_bandwidth}). The adaptive rule resolves to a modality-dependent bandwidth around $0.25$--$0.28$ (Table~\ref{tab:app_adaptive_bw}).}

\begin{table}[ht]
\centering
\captionsetup{position=top,skip=6pt}
\ifreview\color{revcolor}\fi
\begin{minipage}[t]{0.56\linewidth}
\centering
\caption{Bandwidth sensitivity on MIMIC mortality at $50\%$ missingness (five seeds).}
\label{tab:app_bandwidth}
\begin{adjustbox}{max width=\linewidth}
\begin{tabular}{lcc}
\toprule
\textbf{Bandwidth} & M50 AUROC {\small($\uparrow$)} & M50 AUPRC {\small($\uparrow$)} \\
\midrule
Fixed 0.10 & 81.4 \PM 1.4 & 50.4 \PM 3.2 \\
Fixed 0.25 & 81.0 \PM 1.7 & 51.4 \PM 4.0 \\
Fixed 0.50 & 80.6 \PM 1.7 & 50.2 \PM 3.7 \\
Fixed 0.75 & 81.4 \PM 1.2 & 51.8 \PM 3.0 \\
Fixed 1.00 & 81.1 \PM 0.6 & 50.6 \PM 2.0 \\
Fixed 2.00 & 81.3 \PM 1.1 & 51.5 \PM 2.0 \\
Adaptive (median) & 81.7 \PM 1.5 & 50.9 \PM 3.0 \\
\bottomrule
\end{tabular}
\end{adjustbox}
\end{minipage}%
\hfill
\begin{minipage}[t]{0.40\linewidth}
\centering
\caption{Adaptive bandwidth at the final epoch (five seeds).}
\label{tab:app_adaptive_bw}
\begin{adjustbox}{max width=\linewidth}
\begin{tabular}{lc}
\toprule
\textbf{Modality} & $\sigma$ (mean$\pm$std) \\
\midrule
EHR & 0.252 \PM 0.021 \\
CXR & 0.276 \PM 0.027 \\
TXT & 0.278 \PM 0.038 \\
Overall & 0.269 \PM 0.030 \\
\bottomrule
\end{tabular}
\end{adjustbox}
\end{minipage}
\end{table}

\rev{\textbf{Support and batch-size stability.} Keeping $\sigma=1.0$, we vary the training batch size over five seeds and report, per minibatch, the observed raw support ($|B_m|$), the observed effective support ($N^{\mathrm{obs}}_{\mathrm{eff}}=1/\sum_{j} (w^{(m)}_{ij})^2$), and the insufficient-support rate, the fraction of query-containing modality batches where either side has fewer than two references. At batch size $16$, used in the main experiments, the observed raw and effective support are $9.0$ and $8.2$, and only $0.1\%$ of modality batches fail the minimum-support condition.}

\begin{table}[ht]
\centering
\captionsetup{position=top,skip=6pt}
\ifreview\color{revcolor}\fi
\caption{Online support and batch-size stability on MIMIC mortality at $50\%$ missingness, equal-weight mean over five seeds and three modalities.}
\label{tab:app_support}
\begin{adjustbox}{max width=0.9\linewidth}
\begin{tabular}{cccccc}
\toprule
\textbf{Batch} & \textbf{Raw support} & \textbf{Eff.\ support} & \textbf{Insuff.-support rate} & M50 AUROC & M50 AUPRC \\
\midrule
4  & 2.0  & 2.0  & 59.4\% & 78.4 \PM 1.9 & 48.0 \PM 3.9 \\
8  & 4.3  & 4.0  & 7.6\%  & 80.7 \PM 0.8 & 50.0 \PM 1.9 \\
16 & 9.0  & 8.2  & 0.1\%  & 81.1 \PM 0.6 & 50.6 \PM 2.0 \\
32 & 17.9 & 16.5 & 0.0\%  & 79.1 \PM 1.4 & 48.8 \PM 2.8 \\
64 & 35.6 & 33.0 & 0.0\%  & 78.0 \PM 2.4 & 46.2 \PM 4.9 \\
\bottomrule
\end{tabular}
\end{adjustbox}
\end{table}

\rev{\textbf{Controlled CF-target variance.} To isolate reference-set sampling noise from representation learning, we fix the trained model, queries, contexts, projection directions, and frequency grid, and resample an observed reference set of size $R$ 200 times per query, measuring the variance of the resulting CF target averaged over queries, projections, and frequencies. Here $R$ is a controlled reference-set size, not the training batch size. Doubling the reference count approximately halves the measured target variance, and the effective support tracks $R$, indicating that the weights remain distributed across references rather than concentrating on one.}

\begin{table}[ht]
\centering
\captionsetup{position=top,skip=6pt}
\ifreview\color{revcolor}\fi
\caption{Controlled CF-target variance as a function of the reference-set size $R$.}
\label{tab:app_cf_variance}
\begin{adjustbox}{max width=0.6\linewidth}
\begin{tabular}{ccc}
\toprule
\textbf{Reference count $R$} & \textbf{CF-target variance} & \textbf{Effective support} \\
\midrule
2  & $5.445\times10^{-3}$ & 1.93 \\
4  & $2.664\times10^{-3}$ & 3.84 \\
8  & $1.269\times10^{-3}$ & 7.65 \\
16 & $6.526\times10^{-4}$ & 15.35 \\
32 & $3.126\times10^{-4}$ & 30.66 \\
64 & $1.397\times10^{-4}$ & 61.24 \\
\bottomrule
\end{tabular}
\end{adjustbox}
\end{table}

\subsection{Masking Strategy and Mask Ratio Sensitivity}
\label{app:masking_sensitivity}

\del{We decompose}\rev{Table~\ref{tab:masking_ablation} decomposes} the adaptive masking design into learned token selection, EMA guidance, and cross-modal conditioning. This addresses whether gains arise merely from additional capacity or from the proposed masking mechanism.

\begin{table}[h]
\centering
\captionsetup{position=top,skip=6pt}
\caption{Mask ratio sensitivity on MIMIC mortality at 50\% missing modality ratio. Starred entries denote the default setting used in the main experiments.}
\label{tab:app_mask_ratio}
\begin{adjustbox}{max width=0.72\linewidth}
\begin{tabular}{lcccc}
\toprule
\textbf{Varied Modality} & 0.1 & 0.25 & 0.5 & 0.75 \\
\midrule
EHR (CXR=0.75, TXT=0.25) & 83.8 & 83.1 & 81.1$^\star$ & 81.0 \\
CXR (EHR=0.5, TXT=0.25) & 83.3 & 83.8 & 83.6 & 81.1$^\star$ \\
TXT (EHR=0.5, CXR=0.75) & 83.8 & 81.1$^\star$ & 81.6 & 82.9 \\
\bottomrule
\end{tabular}
\end{adjustbox}
\end{table}

\begin{figure}[h]
\centering
\includegraphics[width=0.4\linewidth]{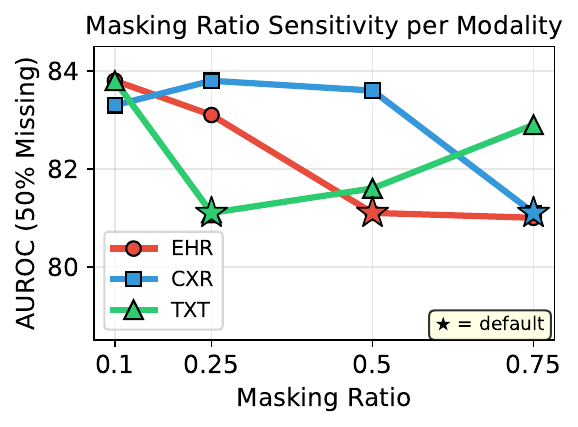}
\caption{Per-modality masking ratio sensitivity on MIMIC mortality at 50\% missing modality ratio. Stars mark the default settings used in the main experiments.}
\label{fig:mask_ratio_sensitivity}
\end{figure}

\del{Performance remains above the strongest baselines across the explored ratios, and the sweep indicates that further validation-based tuning can improve the default configuration.} \rev{Table~\ref{tab:app_mask_ratio} varies the mask ratio of one modality at a time while keeping the other two at their defaults. This is a post-hoc one-factor sensitivity sweep. All main-paper results use a single default mask-ratio configuration held constant across tables, and performance remains above the strongest baselines across the explored ratios.} Figure~\ref{fig:mask_ratio_sensitivity} visualizes the per-modality sensitivity curves.

\subsection{Per-Missing-Configuration Breakdown}
\label{app:missing_case_breakdown}

Aggregate missing-ratio evaluation can hide differences across observed modality subsets. We therefore report deterministic missing-configuration results for \ours\ on mortality, averaged over five seeds (0--4). Each row lists the modalities observed by the model.

\begin{table}[ht]
\centering
\captionsetup{position=top,skip=6pt}
\caption{Per-missing-configuration breakdown for \ours\ on MIMIC mortality. AUROC is reported as mean$\pm$std across five seeds.}
\label{tab:app_missing_case_breakdown}
\begin{adjustbox}{max width=0.72\linewidth}
\begin{tabular}{lc}
\toprule
\textbf{Observed modalities} & AUROC {\small($\uparrow$)} \\
\midrule
EHR+CXR & \rev{81.3 \PM 1.1} \\
EHR+TXT & \rev{84.9 \PM 1.0} \\
CXR+TXT & \rev{84.4 \PM 2.1} \\
EHR only & \rev{76.3 \PM 0.1} \\
CXR only & \rev{75.9 \PM 2.4} \\
TXT only & \rev{82.0 \PM 1.3} \\
\bottomrule
\end{tabular}
\end{adjustbox}
\end{table}

The breakdown shows that the difficulty of latent completion is modality-dependent. \del{Text and EHR carry substantial mortality signal, while CXR-only prediction is substantially harder.} \rev{Subsets that retain text are strongest, with EHR+TXT and CXR+TXT reaching $84.9$ and $84.4$ AUROC, while single-modality EHR and CXR are comparable and lower ($76.3$ and $75.9$).} This \del{is consistent with the modality-combination analysis above and} motivates reporting \del{both aggregate and configuration-specific}\rev{aggregate and per-configuration} robustness.

\rev{\subsection{Limitations and Broader Impacts}
\label{app:limitations}
\ours\ predicts task-relevant latent representations rather than faithful reconstructions of missing inputs, so it is not suited to settings that require human-interpretable recovery. Its context-conditional CF target is formed from a minibatch of observed-side references, so it requires sufficient observed-side support in each minibatch, which a batch size of 16 provides in our setting (Appendix~\ref{app:cf_reliability}). \rev{For the same reason, patients in sparse regions of the context space receive conditional targets built from fewer similar references.} Gains are clearest on in-hospital mortality and smaller on phenotyping and length-of-stay. Our evaluation covers the MIMIC data family and one non-clinical benchmark (CMU-MOSEI), and broader external cohorts, together with calibration and subgroup analysis, remain important future work before clinical deployment.

\rev{More robust prediction under missing modalities may support clinical decision-making when some tests are unavailable. However, imputed representations are not observations, and a model trained on MIMIC data can inherit its cohort biases and degrade under distribution shift. \ours\ should therefore not be used as a standalone clinical tool without prospective validation, calibration, and governance.}}

\section{Detailed Experimental Setup}
\label{app:dataset_details}

\subsection{Dataset Configuration Details}

\textbf{Missing Modality Scenario Construction.} We use two evaluation settings. The first uses the fully paired subset, where samples contain complete modality triples and missing modalities are simulated during training and evaluation. This setting allows controlled comparison across missing patterns, since every held-out modality has a corresponding observed target representation. The second uses the partially paired cohort, where modalities are absent according to the observed clinical data collection and linkage pattern rather than synthetic masking. \del{We utilize the MIMIC benchmark, which combines heterogeneous medical data sources (MIMIC-IV for structured EHR, MIMIC-CXR for chest X-rays, and the radiology reports paired with each CXR study), to evaluate across diverse task types including binary classification (mortality prediction), multi-label classification (phenotyping), and regression (length-of-stay prediction).}

\textbf{MIMIC-IV Dataset Configuration.} We utilize the MIMIC-IV database~\citep{johnson2023mimic}, a large, publicly available database comprising de-identified health-related data. We use the de-identified MIMIC-IV and MIMIC-CXR datasets under credentialed PhysioNet access and follow the corresponding data use agreements; no new patient data are collected. Our data construction follows MedFuse~\citep{hayat2022medfuse}, which inherits the Harutyunyan clinical time-series benchmark~\citep{harutyunyan2019multitask}. Specifically, the EHR stream uses cohort filtering, hourly discretization, carry-forward imputation, and binary observation masks. CXR studies are linked to ICU stays using patient identifiers and split at the patient level to avoid leakage. We extend the EHR--CXR setting with radiology reports, which are naturally paired one-to-one with CXR studies in MIMIC-CXR. Thus, CXR and TXT are jointly present or jointly absent in our tri-modal setup. We employ three complementary modalities:

\begin{itemize}
\item \textbf{Structured time-series Electronic Health Records (EHR):} \del{Contains vital signs, laboratory results, and medication information collected during patient stays. We extract time-series features using sliding windows and normalize values using z-score normalization.}\rev{Contains vital signs and laboratory results from the MedFuse cohort. Measurements are discretized hourly with carry-forward imputation and observation masks, and normalized using z-score normalization.}
\item \textbf{Chest X-ray images (CXR):} Provides visual diagnostic information from radiographic imaging. Images are resized to 224×224 pixels and normalized \del{using ImageNet statistics}\rev{with the SigLIP2 image processor (mean and standard deviation 0.5)}.
\item \textbf{\del{Clinical text reports}\rev{Radiology reports} (TXT):} \del{Includes discharge summaries and nursing notes that capture clinical reasoning and patient narratives.} \rev{The free-text radiology report of the paired chest X-ray study. Discharge summaries and nursing notes are not used.} Text is tokenized using a clinical BERT tokenizer with maximum sequence length of 512.
\end{itemize}

\rev{\textbf{Temporal alignment and leakage screening.} For in-hospital mortality and length-of-stay, the prediction time is 48 hours after ICU admission, and all inputs are restricted to information available by this time. EHR uses hourly measurements from \texttt{intime} to \texttt{intime}$+48$h. Among CXR studies within the admission, we keep only those whose study time falls in $[\texttt{intime}, \texttt{intime}+48\text{h}]$ and pair the most recent one. For the paired radiology report, we additionally require that it was committed to the database before the cutoff, using the \texttt{storetime} field of MIMIC-IV-Note, which rules out reports finalized after the prediction time. Because MIMIC-CXR provides no field corresponding to \texttt{storetime} while the same reports appear in MIMIC-IV-Note with a \texttt{storetime} field, and no crosswalk between MIMIC-CXR \texttt{study\_id} and MIMIC-IV-Note \texttt{note\_id} is released, we link reports by content within each patient and include a study only when the matching procedure identifies a unique MIMIC-IV-Note radiology note.}

\begin{itemize}
\item \textbf{In-Hospital Mortality Prediction:} Binary classification predicting whether a patient \del{will survive their ICU stay}\rev{survives to hospital discharge}. We use \del{4,880} \rev{4,885} training, 540 validation, and 1,373 test samples.
\item \textbf{Length-of-Stay Prediction:} \del{Regression task estimating the remaining duration of a patient's ICU stay after a fixed 48-hour observation window. We use 4,885 training, 540 validation, and 1,373 test samples.}\rev{Regression of the remaining ICU stay after the 48-hour observation window, on the same split as mortality.} \rev{MAE is reported in hours, and $\kappa$ is the linearly weighted Cohen's kappa over 10 day-level bins.}
\item \textbf{Phenotyping:} Multi-label classification simultaneously predicting 25 clinical conditions (e.g., acute renal failure, chronic kidney disease, respiratory failure). We use 7,744 training, 882 validation, and 2,166 test samples.
\end{itemize}

\subsection{Missing Modality Simulation and Evaluation Protocol}

\del{Our experimental design carefully balances training robustness with evaluation comprehensiveness.} To ensure fair comparison across methods, we first extract samples for which all three modalities are available, and then simulate missing modality scenarios during training. Specifically, each training batch is composed of equal proportions (1/3 each) of three conditions: (i) all modalities present, (ii) exactly one modality missing, and (iii) exactly two modalities missing. Within each condition, the specific missing combination is sampled uniformly at random. This balanced protocol forces the model to learn generalizable cross-modal relationships across all levels of data incompleteness rather than memorizing specific missing configurations.

For evaluation, we design systematic missing scenarios that reflect real-world deployment challenges. \rev{At missing ratio $r$, a fraction $r$ of the test samples has missing modalities, and the remaining samples keep all three modalities. The main results use $r=50\%$, and Figure~\ref{fig:missing_ratio} varies $r$ from $0\%$ to $90\%$.} \del{We construct two primary evaluation conditions:}\rev{The samples with missing modalities are split equally between two conditions:}
\begin{itemize}
\item \textbf{Partial Missing Scenarios:} Exactly one modality is missing \del{(50\% of test samples)}\rev{(half of the samples with missing modalities)}, simulating common situations like equipment failure, data corruption, or acquisition constraints.
\item \textbf{Severe Missing Scenarios:} Exactly two modalities are missing \del{(remaining 50\% of test samples)}\rev{(the other half)}, representing critical situations where only minimal information is available.
\end{itemize}

This balanced protocol ensures comprehensive assessment across different levels of data incompleteness and provides insights into model degradation patterns under increasing data scarcity. \del{All experiments are conducted with five independent runs using different random seeds, and we report mean performance and standard deviation across runs to ensure statistical significance and reproducibility.} \rev{We report the mean and standard deviation over five seeds (paired significance tests in Appendix~\ref{app:significance}).}

\subsection{Baseline Implementation Details}
\label{app:baseline_details}

\del{We adapt state-of-the-art multimodal fusion methods to our heterogeneous trimodal medical setting. All methods use our shared encoder backbone (Transformer for EHR, SigLIP2 for CXR, CXR-BERT for TXT) with features projected to a common 256-dimensional space. Table~\ref{tab:baseline_summary} summarizes each baseline's core mechanism and key adaptation to our setting.}\rev{All baselines use our shared encoder backbone (Transformer for EHR, SigLIP2 for CXR, CXR-BERT for TXT) with a common 256-dimensional feature space; Table~\ref{tab:baseline_summary} summarizes their adaptations.}

\begin{table*}[t]
\centering
\captionsetup{position=top,skip=6pt}
\caption{Summary of baseline methods and adaptations to the trimodal heterogeneous setting.}
\label{tab:baseline_summary}
\adjustbox{max width=\textwidth}{
\begin{tabular}{llll}
\toprule
\textbf{Method} & \textbf{Strategy} & \textbf{Core Mechanism} & \textbf{Key Adaptation} \\
\midrule
SMIL~\citep{ma2021smil} & Meta-learning & Bayesian prototype imputation & Learnable prototype banks; bi-level opt.\ for $\ge$2 modalities \\
MUSE~\citep{wu2024multimodal} & Graph contrastive & Patient--modality bipartite graph + InfoNCE & EdgeSAGE on projected features; excluded from LoS$^\dagger$ \\
ShaSpec~\citep{wang2023multi} & Disentanglement & Shared/specific encoders + domain classifier & Shared MLP replaces 3D conv; proxy feature for missing mod. \\
DRIM~\citep{robinet2024drim} & Disentanglement & Adversarial shared/unique decomposition & Deep encoder copies; two-scale masked attention preserved \\
M3Care~\citep{zhang2022m3care} & Imputation & Task-guided deep kernels + GCN & Common-dim projection before similarity computation \\
DiCMoR~\citep{wang2023distribution} & Generative & Glow normalizing flows + class-cond.\ prior & Per-modality flows with shared prior; excluded from LoS$^\dagger$ \\
FuseMoE~\citep{han2024fusemoe} & MoE & Sparse MoE + Laplace gating & Learnable tokens for missing mod.\ routed through experts \\
Flex-MoE~\citep{yun2024flexmoe} & MoE & Missing modality bank + sparse expert routing & Tri-modal bank indexed by observed/missing mod.\ combination \\
SimMLM~\citep{li2025simmlm} & MoE & Dynamic MoE + MoFe ranking loss & Heterogeneous encoders replace U-Net experts \\
Robult~\citep{nguyen2025robult} & PID & Redundancy/Unique/Synergy decomposition & Attention fusion with residual MLP; fully supervised mode \\
\midrule
\multicolumn{4}{l}{\textit{Cross-modal representation learning (not originally designed for missing modalities)}} \\
M3-JEPA~\citep{lei2025m3jepa} & JEPA & Joint embedding prediction + MMoE predictor & All 6 pairwise directions; alternating gradient descent \\
\bottomrule
\multicolumn{4}{l}{\footnotesize $^\dagger$Excluded from length-of-stay prediction due to requirement of discrete class labels.}
\end{tabular}
}
\end{table*}

\textbf{Non-trivial adaptations.}
Several baselines required substantial modifications beyond encoder replacement:
\begin{itemize}
\item \textbf{ShaSpec}: The original shared 3D convolutional encoder is replaced with a shared MLP over heterogeneous encoder outputs. The compositional layer fuses shared and specific features via $\hat{h}_m = h^s_m + \text{MLP}([h^s_m \| h^d_m])$; missing modalities use the first available modality's shared feature as proxy.
\item \textbf{M3-JEPA}: Extended from bimodal to all 6 pairwise prediction directions, computing JEPA loss only when both source and target modalities are available.
\item \textbf{DiCMoR}: Per-modality Glow flows share a single class-conditional prior, with cross-modal Transformer fusion applied after reconstruction.
\item \textbf{Flex-MoE}: We adapt the missing modality bank to EHR, CXR, and TXT combinations and keep the sparse expert routing design.
\end{itemize}

\subsection{Synthetic Experiment Details}
\label{app:synthetic_details}

\textbf{Data generation.} We sample a 2D latent variable $\mathbf{s}=(s_1,s_2)$ on a ring with radius $r\sim\mathcal{N}(1.0, 0.04)$ and uniformly random angle $\theta\in[0,2\pi)$. The angle determines the class label among $C{=}16$ equally-spaced sectors. Each of the 12 modalities observes $\mathbf{s}$ through a 1D linear projection $z_m = \mathbf{w}_m^\top\mathbf{s}+\epsilon_m$, where $\mathbf{w}_m=(\cos\frac{m\pi}{12},\sin\frac{m\pi}{12})$ and $\epsilon_m\sim\mathcal{N}(0,0.0225)$. Observations are quantized ($q{=}0.05$) and clipped to $[-2,2]$. We generate 5{,}000 training and 2{,}000 test samples.

\textbf{Model architecture.} Each scalar observation $z_m$ is embedded into a 32-dimensional vector via a modality-specific linear projection (implemented as grouped 1D convolution). A mean-pooling context aggregator computes a context vector $\mathbf{c}\in\mathbb{R}^{64}$ from the observed embeddings. A two-layer MLP predictor maps $\mathbf{c}$ to predicted embeddings for all 12 modalities. The filled embeddings (observed $+$ imputed) are processed by a 2-layer Transformer fusion module with 4 heads, followed by a linear classifier.

\textbf{Fill strategies.} We compare seven strategies: (1)~\emph{Zero}: fill with zeros; (2)~\emph{Mean}: fill with per-modality mean embedding computed from training data; (3)~\emph{Learned}: fill with a learnable token per modality; (4)~\emph{MSE}: use the predictor output with supervised MSE loss against ground-truth embeddings; (5)~\emph{EP}: marginal characteristic function matching via random projections; (6)~\emph{MMD}: marginal moment matching using a Gaussian kernel between predicted and observed embeddings; (7)~\emph{CF} (Ours): context-conditional CF matching as described in Section~\ref{sec:context_cf}. All methods share the same backbone architecture and differ only in the fill mechanism and auxiliary loss.

\textbf{Training.} All models are trained for 100 epochs with AdamW (lr$=$1e-3, batch size 128). During training, each modality is independently dropped with probability $p_{\text{miss}}{=}0.5$, ensuring at least one modality is observed. The reconstruction loss weight is $1.0$. For evaluation, we fix exactly $M$ observed modalities (randomly chosen) and report accuracy averaged over 10 random mask trials.

\section{Implementation Details}
\label{app:implementation_details}

\subsection{Model Architecture Details}

\textbf{Modality-Specific Encoders.} For MIMIC-IV, we employ domain-specific encoders optimized for each data type:
\begin{itemize}
\item \textbf{EHR Encoder:} A 2-layer Transformer encoder with 4 attention heads and hidden dimension 256. We \del{apply}\rev{use} temporal positional encoding to capture \del{time-series} patterns in vital signs and lab results.
\item \textbf{CXR Encoder:} SigLIP2~\citep{tschannen2025siglip} vision transformer initialized from weights pretrained on large-scale image-text pairs, with input resolution 224×224.
\item \textbf{TXT Encoder:} CXR-BERT~\citep{boecking2022making}, using the \texttt{CXR-BERT-Specialized} checkpoint trained on clinical text, with maximum sequence length 512 and hidden dimension 768.
\end{itemize}

\del{The CXR and TXT encoders are initialized from publicly available pretrained weights, while the EHR encoder is trained from scratch. All components are trained end-to-end without a separate pretraining stage.}\rev{The TXT encoder is initialized from public pretrained weights, and the EHR encoder is trained from scratch. For each MIMIC task, the CXR encoder of \ours\ and all baselines is initialized from the corresponding CXR-only model, trained from the public SigLIP2 weights on the training partition of the same patient-level split, and the same checkpoint is used for all five seeds. After this initialization, all components are trained end-to-end.}

\textbf{Cross-Modal Components.} The representation predictor $g_\phi$ is implemented as a 2-layer Transformer with:
\begin{itemize}
\item Hidden dimension: 256
\item Attention heads: 8  
\item Dropout rate: 0.3
\item Layer normalization applied before each sub-layer
\item Residual connections around each sub-layer
\end{itemize}

The mask predictor $h_\omega$ \del{shares the same architecture as $g_\phi$ but operates on concatenated representations to generate masking scores}\rev{is a scoring head on the token outputs of the EMA predictor $g_{\bar\phi}$ that produces one masking score per token}. The fusion module $f_\psi$ is a single-layer Transformer that aggregates multimodal representations for final prediction, with output dimension matching the number of classes for each task.

\subsection{Training Configuration Details}

\textbf{Optimization Settings.} We train all models using the Adam optimizer~\citep{kingma2015adam} with the following task-specific configurations:

\begin{table}[h]
\centering
\captionsetup{position=top,skip=6pt}
\caption{Task-specific training configurations.}
\adjustbox{max width=\linewidth}{
    \begin{tabular}{lccc}
    \toprule
    \textbf{Task} & \textbf{Learning Rate} & \textbf{Batch Size} & \textbf{Epochs} \\
    \midrule
    MIMIC-IV Mortality & $1 \times 10^{-5}$ & 16 & 100 \\
    MIMIC-IV Phenotyping & $5 \times 10^{-5}$ & 16 & 100 \\
    MIMIC-IV Length-of-Stay & $5 \times 10^{-5}$ & 16 & 100 \\
    \bottomrule
    \end{tabular}
}
\end{table}

We apply gradient clipping with maximum norm 1.0 to prevent gradient explosion. Early stopping is employed based on validation performance with patience of 10 epochs. Experiments were conducted on NVIDIA RTX 3090 24GB and NVIDIA RTX A6000 48GB GPUs, with training time varying by dataset, modality configuration, and missingness setting. Inference cost and training overhead are reported in Appendix~\ref{app:computational_cost}.%

\textbf{Regularization.} We apply dropout with rate 0.3 to all Transformer layers. For the loss weights, we set $\alpha=0.01$ for observed modality reconstruction ($\mathcal{L}_{\text{obs}}$), $\beta=0.01$ for cross-modal consistency ($\mathcal{L}_{\text{cross}}$), and $\gamma=0.1$ for the \del{context-aware}\rev{context-conditional} CF alignment ($\mathcal{L}_{\text{CF}}$). These weights were determined through grid search on validation sets.

The mask predictor uses exponential moving average (EMA) updates with decay coefficient $\lambda=0.996$ to provide stable masking guidance. \rev{For $\mathcal{L}_{\text{cross}}$, we mask a larger fraction of tokens than for $\mathcal{L}_{\text{obs}}$.} This dual-ratio strategy encourages the model to rely more heavily on predicted missing representations during cross-modal consistency learning.

\subsection{Implementation of Context-Aware Conditional Distribution Alignment}
\label{app:cf_impl}

\begin{figure}[t]
    \centering
    \begin{minipage}[c]{0.40\linewidth}
        \centering
        \includegraphics[width=\linewidth]{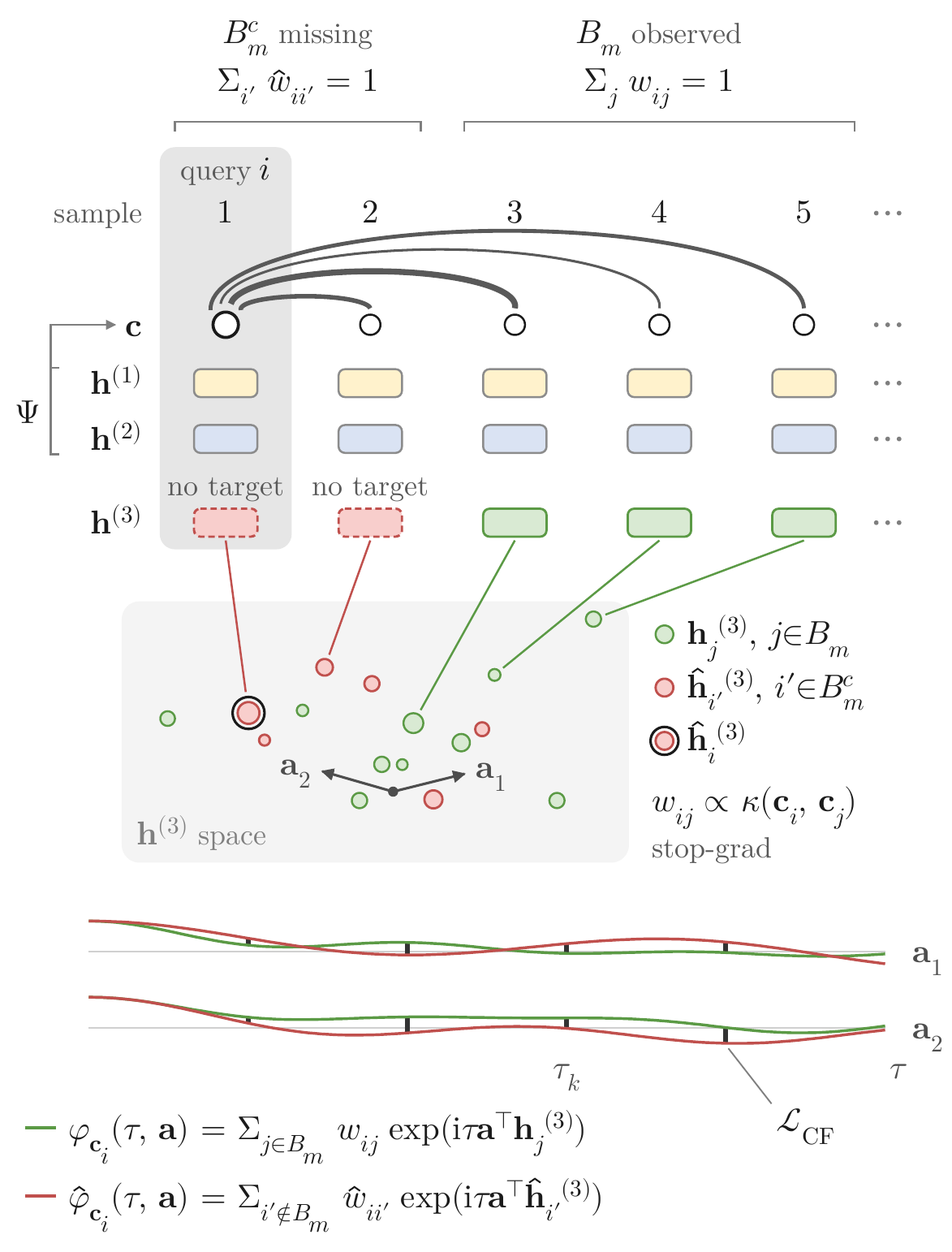}
    \end{minipage}\hfill
    \begin{minipage}[c]{0.56\linewidth}
        \caption{\textbf{Context-conditional CF matching on a minibatch.} Columns are samples that miss modality $m{=}3$ ($B_m^c$, including the query $i$) or observe it ($B_m$), and rows are the context $\rvc$, built by $\Psi$ from the observed embeddings, and the pooled embeddings. The imputations $\widehat{\rvh}\sth{3}$ have no target. The NW weights $w_{ij}$ and $\widehat{w}_{ii'}$, drawn as arc width and point radius, are normalized within $B_m$ and $B_m^c$, respectively, and detached from the computation graph. $\mathcal{L}_{\text{CF}}$ averages the squared gaps between the two CF estimates (real parts shown) over projections $\rva_\ell$, frequencies $\tau_k$, and queries.}
        \label{fig:cf}
    \end{minipage}
\end{figure}

\paragraph{Computational considerations.}
The proposed \del{context-aware conditional}\rev{context-conditional} CF alignment involves computing pairwise context similarities within a mini-batch, which incurs a quadratic complexity in the batch size.
Specifically, evaluating the kernel weights $\kappa(\rvc_i,\rvc_j)$ for all sample pairs scales as $\mathcal{O}(n^2)$ for a minibatch of $n=|\gB|$ samples.
In practice, this cost can be mitigated by restricting the kernel computation to a subset of nearest neighbors in the context space or by subsampling reference samples $j$ when estimating the conditional ECF, without affecting the overall formulation.

\paragraph{Stability and implementation details.}
As in Section~\ref{sec:context_cf}, the kernel weights are normalized for each query and detached from the computation graph.
We use $N_a=128$ random projection directions sampled uniformly from the unit sphere $\mathbb{S}^{d-1}$, $N_\tau=64$ \del{frequency samples drawn uniformly from $[-t_{\max}, t_{\max}]$ with $t_{\max}=5.0$}\rev{frequencies $\tau_k$ drawn uniformly from $[-\tau_{\max}, \tau_{\max}]$ with $\tau_{\max}=5.0$}, and kernel bandwidth $\sigma=1.0$ for the Gaussian context similarity kernel. Both projections and frequencies are resampled at each training step to ensure diverse coverage of the distribution space.

\end{document}